\pdfoutput=1
\documentclass[11pt,letterpaper]{article}
\usepackage[T1]{fontenc}
\usepackage[utf8]{inputenc}
\usepackage[letterpaper,top=0.95in,bottom=0.95in,left=0.95in,right=0.95in,headheight=14pt,headsep=12pt,footskip=25pt]{geometry}
\usepackage{amsmath}
\usepackage{newtxtext,newtxmath}
\usepackage{microtype,graphicx,booktabs,caption,placeins,fancyhdr}
\usepackage{titlesec,float}
\usepackage[numbers,sort&compress]{natbib}
\usepackage{xcolor}
\definecolor{linkink}{HTML}{164666}
\usepackage{xurl}
\usepackage[colorlinks=true,linkcolor=linkink,citecolor=linkink,urlcolor=linkink,bookmarksnumbered=true,pdfencoding=auto]{hyperref}
\hypersetup{pdftitle={MineralPose: Scaling Data for Generalizable Grain Analysis in Rock Thin Sections},pdfauthor={Kaiqiang Zhang, Chengwu Xu, Xinming Wu, Haitao Xue, Huan Fan}}
\titleformat{\section}{\large\bfseries}{\thesection}{.75em}{}
\titleformat{\subsection}{\normalsize\bfseries}{\thesubsection}{.75em}{}
\titlespacing*{\section}{0pt}{13pt plus 3pt minus 3pt}{6pt}
\titlespacing*{\subsection}{0pt}{10pt plus 3pt minus 2pt}{4pt}
\begin{document}
\thispagestyle{plain}
\vspace*{-12pt}
\noindent\rule{\textwidth}{1.45pt}\par
\begin{center}
\vspace{-4pt}
{\fontsize{20.5}{24}\selectfont\bfseries MineralPose: Scaling Data for Generalizable\\
Grain Analysis in Rock Thin Sections\par}
\vspace{2pt}
\hrule height .65pt
\vspace{8pt}
{\large Kaiqiang Zhang$^{1}$\hspace{1.05em}Chengwu Xu$^{2}$\hspace{1.05em}Xinming Wu$^{3}$\hspace{1.05em}Haitao Xue$^{1}$\hspace{1.05em}Huan Fan$^{4}$\par}
\vspace{4pt}
{\small $^{1}$\,China University of Petroleum (East China)\quad $^{2}$\,Northeast Petroleum University\\[1pt]$^{3}$\,University of Science and Technology of China\quad $^{4}$\,Hainan Branch, CNOOC China Limited\par}
\vspace{3.5pt}
{\footnotesize \textbf{Project page:} \url{https://shipcommander.github.io/MineralPose/}\quad$\cdot$\quad \textbf{Code:} \url{https://github.com/shipcommander/MineralPose}\\[1pt]\textbf{Online platform:} \url{https://www.insightcore.cn/}\par}
\end{center}
\begingroup
\setlength{\intextsep}{6pt}
\begin{figure}[H]
\centering
\includegraphics[width=0.92\linewidth]{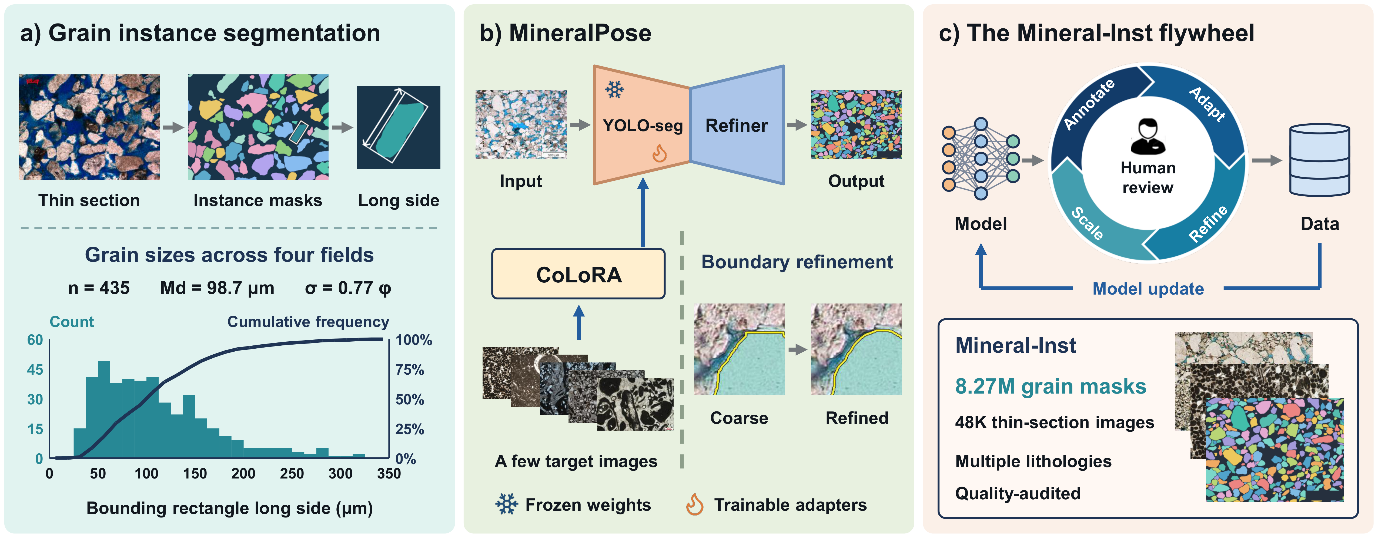}
\caption{Overview of the study. (a) Each mineral grain in a thin section is segmented as a separate instance to determine the grain size distribution. (b) MineralPose combines YOLO-seg with Refiner, which corrects jagged boundaries in the coarse masks. CoLoRA adapts the model to a new geological setting using a few target-domain images. (c) The model assists human annotators, who return corrected masks to the training set. This process yielded Mineral-Inst, with 48,000 thin-section images and 8.267 million grain masks.}\label{fig1}
\end{figure}
\endgroup
\vspace{2pt}
\begin{list}{}{\leftmargin=0.8em\rightmargin=0.8em\topsep=0pt}
\item[]\small
\centerline{\large\bfseries Abstract}
\vspace{4pt}\noindent Grain size analysis of rock thin sections helps reconstruct sediment transport and depositional environments and assess reservoir properties. Automated analysis depends on identifying individual grains and measuring their geometry accurately. Although geoscientists have acquired large collections of thin-section images, the cost of manual annotation and the lack of systematic data management limit their use in training models that generalize across regions. We developed a four-stage data flywheel that integrates model-assisted annotation, few-shot domain adaptation, manual correction, and the return of corrected examples to the training set. Each model update helps annotators process the next batch of images. Through this workflow, we developed MineralPose, a lightweight instance segmentation model designed for accurate grain delineation and efficient iteration, and built Mineral-Inst, a dataset of 48,000 thin-section images and 8.267 million grain masks spanning multiple lithologies. Across 13 held-out sources, increasing the training set tenfold improved mean mask average precision by 12.34 percentage points, about 2.4 times the gain from a 23-fold increase in model parameters at the same number of training epochs. The smallest model trained on 5,000 images outperformed the largest model trained on 1,000 images on every source. Increasing the training set also improved performance across four segmentation architectures. The resulting grain masks support quantitative analysis of grain size distributions, sorting, shape, and orientation. These results highlight the value of systematically collecting and reusing diverse geological data to improve generalization across regions.\par
\vspace{4pt}
\end{list}
\clearpage

\section{Introduction}\label{sec:intro}
Petrographic examination of thin sections prepared from drill cores allows geologists to identify minerals and characterize grain textures and pore structure in sedimentary rocks. Relating these microscopic features to reservoir properties is central to hydrocarbon exploration and reservoir evaluation~\cite{r1,r2,r3}. Grain size distributions, sorting, and shape record the processes of sediment transport and deposition~\cite{r4,r5,r6}. At the pore scale, these properties govern initial intergranular porosity, pore-throat geometry, and the evolution of compaction and cementation during burial~\cite{r7,r8,r9}.

With the widespread adoption of digital microscopy and whole-slide scanning, the petroleum industry and geological surveys have amassed large collections of core thin-section images, enabling high-throughput quantitative characterization of reservoirs~\cite{r10}. Yet few tools can analyze these collections automatically. A major obstacle is the lack of a general segmentation algorithm that reliably locates individual mineral grains across lithologies and study areas.

Unlike sieving or laser diffraction, thin-section microscopy preserves the original packing of grains in an intact section of rock. Quantifying grain geometry therefore requires assigning each grain pixel to an individual grain, a task known as grain instance segmentation~\cite{r11}. In practice, analysts still measure grains largely by hand under a microscope, typically sampling only about 300 grains per thin section. This process is laborious and sensitive to observer experience and sampling bias~\cite{r2,r3,r6}. Segmentation errors propagate into grain size measurements and reservoir evaluations, affecting the reliability of geological interpretations. Accurate automated segmentation is particularly challenging because grain shape, size range, packing density, degree of diagenetic alteration, and imaging conditions vary widely across geological settings~\cite{r3,r12}.

Early region-growing and conventional machine learning methods developed for thin-section images fell short when applied to reservoir rocks~\cite{r13,r14,r15,r16}. They often required manual adjustment of thresholds or segmentation parameters for each image. This dependence on manual tuning makes it difficult to keep pace with the growing volume of scanned thin sections. More recently, researchers have applied deep learning methods from computer vision to lithology classification, semantic segmentation of pores, and grain identification~\cite{r3,r11,r12,r17,r18,r19}. These methods can achieve high accuracy but depend heavily on large annotated training sets~\cite{r20,r21}.

Grains in core thin sections are densely packed, often in close contact, with indistinct boundaries and local dissolution features. Tracing every grain to produce pixel-level reference masks is therefore extremely time-consuming~\cite{r3,r11}. Most annotated thin-section datasets are small and cover only a few wells or a single lithology~\cite{r3,r12,r22}. Many public datasets provide image-level lithology labels or pixel-level semantic labels that do not distinguish adjacent grains~\cite{r17,r19}. Models trained on these labels cannot directly yield measurements of individual grain geometry. The scarcity of large, instance-annotated datasets spanning multiple lithologies, together with the loss of accuracy and difficulty of deployment in new study areas~\cite{r23}, limits the development of general-purpose grain instance segmentation models.

We aim to develop an efficient, scalable framework for automated mineral grain instance segmentation across lithologies, geographic regions, and imaging conditions. This requires both a method for producing pixel-level training data and a deep learning pipeline that uses those data to delineate grain boundaries accurately while allowing frequent model updates (Figure~\ref{fig1}).

To meet the first requirement, we developed a four-stage, human-in-the-loop data flywheel. It combines model-assisted annotation, few-shot domain adaptation, and manual correction, feeding newly corrected examples back into training to increase annotation throughput while progressively reducing human intervention. We used this process to build Mineral-Inst, a multi-lithology dataset of 48,000 core thin-section images and 8.267 million grain masks.

To meet the second requirement, we developed MineralPose. A lightweight instance segmentation network rapidly locates grains, and a local refinement module recovers their contours at the original image resolution. This design supports rapid model updates and efficient batch inference while maintaining segmentation accuracy and boundary quality. A few corrected examples also allow rapid adaptation to study areas with markedly different visual characteristics. Cross-source benchmarks on Mineral-Inst showed that expanding the training set yielded substantially larger gains in generalization than increasing model capacity alone.

To make the workflow accessible to geoscientists, we developed InsightCore, a web platform where researchers and engineers can segment grains and generate standardized grain size reports. We plan to release Mineral-Inst in stages, subject to confidentiality and data licensing requirements, to support the development of general-purpose models for thin-section grain size analysis.

\section{Building the Mineral-Inst dataset}\label{sec:dataset}
\begin{figure}[!htbp]
\centering
\includegraphics[width=1\linewidth,height=.81\textheight,keepaspectratio]{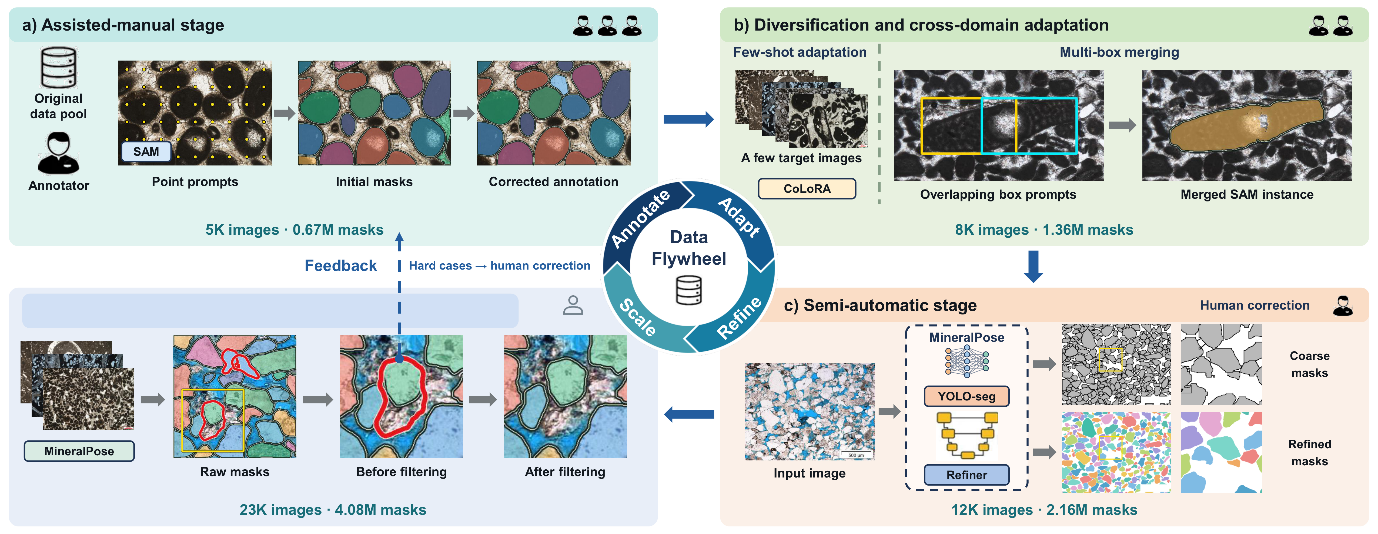}
\caption{The Mineral-Inst data flywheel. (a) Annotators interactively segment grains with SAM. (b) Few-shot adaptation and merging predictions from overlapping box prompts extend annotation to a wider range of thin sections. (c) MineralPose generates initial masks for manual correction. (d) The model segments grains in batches and filters low-quality masks. The central arrows trace the cycle of annotation, model adaptation, mask refinement, and dataset expansion. Red contours mark masks to be filtered out. Dashed arrows indicate how difficult examples return for review.}\label{fig2}
\end{figure}

Existing core thin-section datasets for mineral grain instance segmentation are limited in both size and coverage~\cite{r3,r11,r12,r22}. A major reason is the time required for annotators to trace the boundaries of densely packed grains one by one. We developed a four-stage workflow for producing instance masks at scale (Figure~\ref{fig2}). We first collected approximately 100,000 original thin-section images spanning multiple lithologies and imaging conditions from open datasets, publicly available online resources, and laboratory microscopy. We screened the images for quality, removed duplicates, and divided exceptionally large fields of view into a grid of tiles.

We then proceeded through four stages requiring progressively less human intervention, from assisted manual annotation (Figure~\ref{fig2}a) through diversification and cross-domain adaptation (Figure~\ref{fig2}b) and semiautomatic annotation (Figure~\ref{fig2}c) to fully automatic annotation (Figure~\ref{fig2}d). At each iteration, we added the newly corrected annotations to the training set and updated the model. As predictions improved, fewer errors required manual correction and the cost of annotating each additional thin section fell. Once the model generalized reliably across study areas, we switched to automated batch processing, returning only poorly segmented regions and difficult examples from new domains for manual review.

\subsection{Assisted manual annotation}\label{sec:stage1}
The high density of grains in core thin sections makes manual tracing prohibitively expensive. We therefore developed an interactive annotation tool, InsightCore, using PyQt6. From the outset, we used the general segmentation capabilities of the Segment Anything Model (SAM)~\cite{r20} to generate initial grain masks from a uniform grid of point prompts across each field of view. Annotators corrected missed or incorrectly segmented grains in real time using foreground and background points, then refined the contours with pixel-level brush and tracing tools~\cite{r20,r24,r25}. We assigned all grains to a single class, ``mineral.'' Annotators marked every grain in the field of view without identifying its mineral species.

After completing the first batch of annotations, we used the model to assist subsequent annotation and updated it iteratively using the corrections. Automatic segmentation of an entire image with a uniform point grid and non-maximum suppression (NMS) was computationally expensive and prone to oversegmentation and other errors on unfamiliar mineral textures. We therefore introduced the lightweight YOLO26n-seg model~\cite{r26} to locate grains rapidly. Its predicted bounding boxes and coarse masks served as inputs to the SAM prompt encoder~\cite{r20}, combining fast localization with accurate boundary delineation. This stage focused on clastic rocks and yielded 670,000 masks from 5,000 images, or about 134 masks per image.

\subsection{Diversification and cross-domain adaptation}\label{sec:stage2}
We expanded the dataset to include thin sections at different scales and across lithologies, including samples with poor sorting and complex grain shapes~\cite{r27}. We extended the interactive tools in InsightCore beyond the standard SAM box and point prompts~\cite{r20,r24}. For large, irregular grains that were difficult to capture with a single box, annotators could place several overlapping boxes and merge the resulting masks into one instance. Manual tracing remained available for grains with exceptionally indistinct boundaries.

When images from a new domain differed markedly from the training images, poor zero-shot performance slowed annotation~\cite{r23,r24}. However, thin sections from the same well interval and fields of view from a single whole-slide scan often share similar grain textures and optical backgrounds. We exploited this consistency by annotating a few representative target-domain images and adapting the model through low-rank fine-tuning with CoLoRA (Section~\ref{sec:colora})~\cite{r28,r29}. Combining interactive annotation with few-shot adaptation added 8,000 images and 1.36 million masks, averaging about 170 masks per image. The dataset grew to 13,000 images and 2.03 million masks.

\subsection{Semiautomatic annotation}\label{sec:stage3}
With training data from multiple sources collected in the first two stages, the model could reliably segment grains with clear boundaries. Refining masks with SAM during annotation then became the main bottleneck. SAM resized each crop to a fixed resolution before decoding, so processing time increased with grain density. We replaced this step with Refiner~\cite{r30,r31}, a lightweight boundary refinement module (Section~\ref{sec:refiner}). Cascading YOLO26n-seg~\cite{r26} and Refiner yielded the two-stage MineralPose model (Section~\ref{sec:coarse}). Compared with the uniform point grid and YOLO-assisted prompting used in the first stage, MineralPose allowed multiple grains to be refined in a single batch. Annotators mainly corrected inaccurate contours and added missed grains. This stage contributed 12,000 images and 2.16 million masks, or about 180 masks per image, bringing the totals to 25,000 images and 4.19 million masks.

\subsection{Automated annotation and data feedback}\label{sec:stage4}
As MineralPose generalized more reliably across study areas, we moved to fully automatic annotation. MineralPose processed core thin-section images in batches, and we routed predictions according to data source, segmentation difficulty, and confidence (Figure~\ref{fig2}d). High-confidence predictions passed screening quickly and required only minor local corrections in InsightCore before entering the dataset. We queued intermediate-confidence examples for another inference pass after updating the base model with new data. This allowed the updated model to produce high-confidence predictions for additional examples. Annotators reviewed and corrected low-confidence regions and poorly segmented images from new study areas in InsightCore. We continually added screened and corrected examples from new domains to the main data pool and used them to update the base model~\cite{r32}. This completed the feedback loop in which new data improve the model, and better generalization makes it easier to annotate further data.

\begin{figure}[!htbp]
\centering
\includegraphics[width=0.9\linewidth,height=.81\textheight,keepaspectratio]{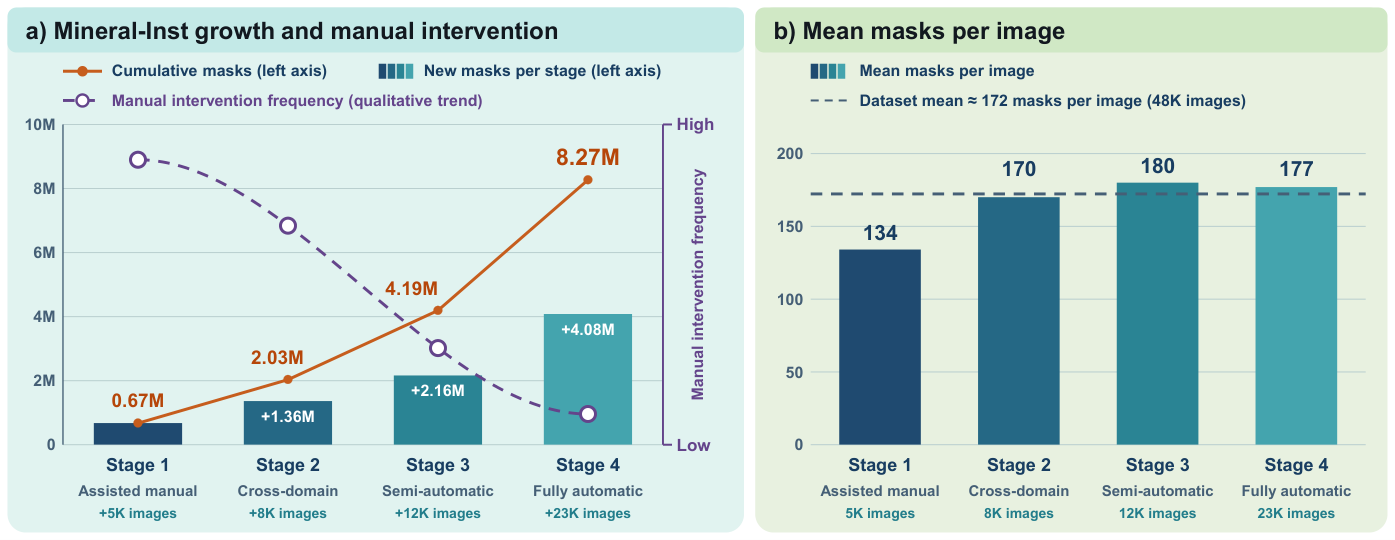}
\caption{Growth of Mineral-Inst and changes in human involvement. (a) Bars show the number of masks added at each stage, the orange line shows the cumulative total, and the dashed purple line indicates the qualitative trend in the frequency of human intervention. (b) Mean number of masks per image at each stage. The horizontal dashed line marks the overall dataset mean.}\label{fig3}
\end{figure}

\begin{figure}[!htbp]
\centering
\includegraphics[width=0.86\linewidth,height=.81\textheight,keepaspectratio]{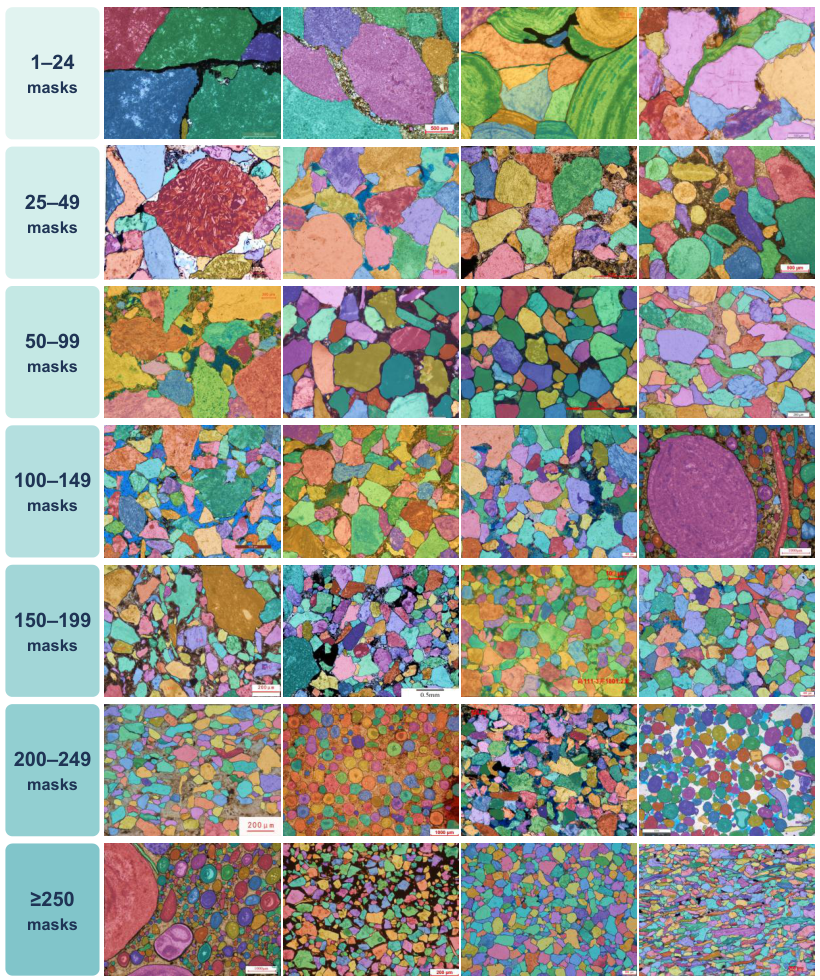}
\caption{Examples from Mineral-Inst grouped by the number of grain masks per image. From top to bottom, the rows show images with 1--24, 25--49, 50--99, 100--149, 150--199, 200--249, and \(\geq\)250 masks. Colors distinguish adjacent grains.}\label{fig4}
\end{figure}

In this stage, we processed 23,000 images and added 4.077 million grain masks, bringing Mineral-Inst to 48,000 images and 8.267 million masks (Figure~\ref{fig3}a). The dataset averaged about 172 grain masks per image, with stage averages of 134, 170, 180, and 177, respectively (Figure~\ref{fig3}b). Because grain density varied considerably among fields of view, we grouped images into seven ranges by mask count and selected representative examples from each range (Figure~\ref{fig4}).

\section{MineralPose}\label{sec:model}

\subsection{Efficient coarse segmentation}\label{sec:coarse}
\begin{figure}[!htbp]
\centering
\includegraphics[width=1\linewidth,height=.81\textheight,keepaspectratio]{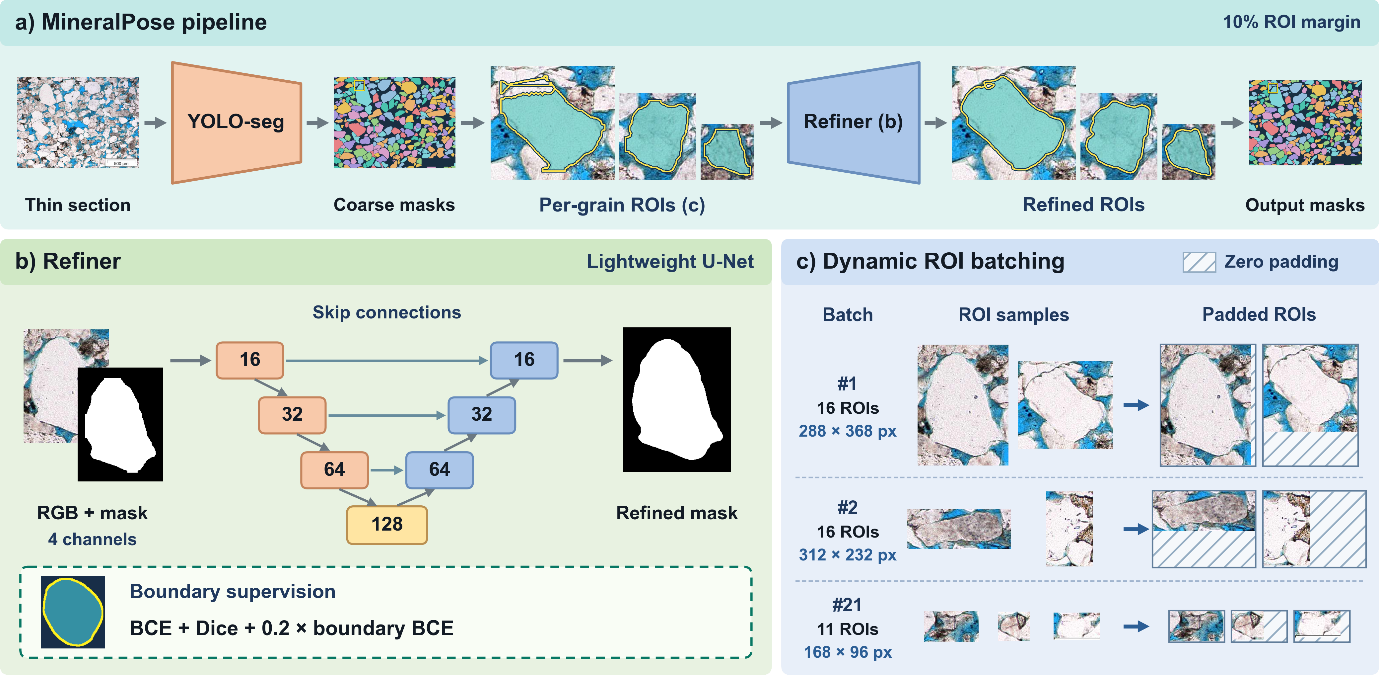}
\caption{MineralPose architecture. (a) Grain instance segmentation pipeline. (b) Refiner architecture. (c) Dynamic batching at native resolution. The dashed green box indicates boundary supervision used only during training. Hatching denotes zero padding.}\label{fig5}
\end{figure}

At each iteration of the data engine, we update the model with new annotations and use the updated model to help annotate the next batch of thin-section images. Frequent updates require accurate segmentation, fast training, and efficient inference. MineralPose uses a model from the YOLO26-seg family to locate grains and generate coarse masks, followed by an independently trained network, Refiner, to refine grain boundaries. We keep the Refiner weights fixed when updating the coarse segmentation network (Figure~\ref{fig5}a). The coarse network adopts the prototype mask strategy introduced in YOLACT~\cite{r33}. Two parallel branches predict a shared set of prototype masks and a set of mask coefficients for each instance. The network combines the prototypes linearly using the coefficients for each instance and applies a sigmoid function to the result. The resulting mask matrix is

\begin{equation}
M=\sigma\!\left(PC^{\mathsf T}\right)
\end{equation}
\noindent where \(P\in\mathbb{R}^{HW\times K}\) is the matrix of \(K\) prototype masks and \(C\in\mathbb{R}^{N\times K}\) is the matrix of mask coefficients for the \(N\) predicted instances.

Shared prototypes make it efficient to segment many grains at once. Their spatial resolution, however, is lower than that of the input image, limiting the detail in each mask. Upsampling and binarization can produce stair-step edges that obscure the local geometry of a grain. We therefore follow the coarse network with Refiner, a lightweight network that uses the original high-resolution image to reconstruct each grain boundary.

\subsection{Local boundary refinement at native resolution with Refiner}\label{sec:refiner}
Refiner takes a thin-section image crop and its corresponding coarse mask as input and predicts a refined mask for the target grain (Figure~\ref{fig5}b). For each instance predicted by the main segmentation network, we extend the bounding box by 10\% of its width on each side and by 10\% of its height at the top and bottom. We then crop the original image and the coarse mask at the same coordinates. Concatenating the binary coarse mask with the RGB image as a fourth channel provides a spatial prior for the target grain.

Refiner is based on a lightweight U-Net~\cite{r34}. The encoder has four resolution levels with 16, 32, 64, and 128 channels, respectively. Each level contains two convolutional blocks, each comprising a 3~\(\times\)~3 convolution, group normalization~\cite{r35}, and a SiLU activation, in that order. Max pooling with a stride of 2 downsamples the feature maps between levels. The decoder progressively restores spatial resolution by bilinear interpolation and integrates features from the corresponding encoder levels through skip connections. A final 1~\(\times\)~1 convolution produces a single-channel prediction with the same spatial dimensions as the input crop. The network has 488,145 parameters, requiring approximately 1.86~MiB of storage for the weights in 32-bit floating-point format.

\begin{figure}[H]
\centering
\includegraphics[width=1\linewidth,height=.81\textheight,keepaspectratio]{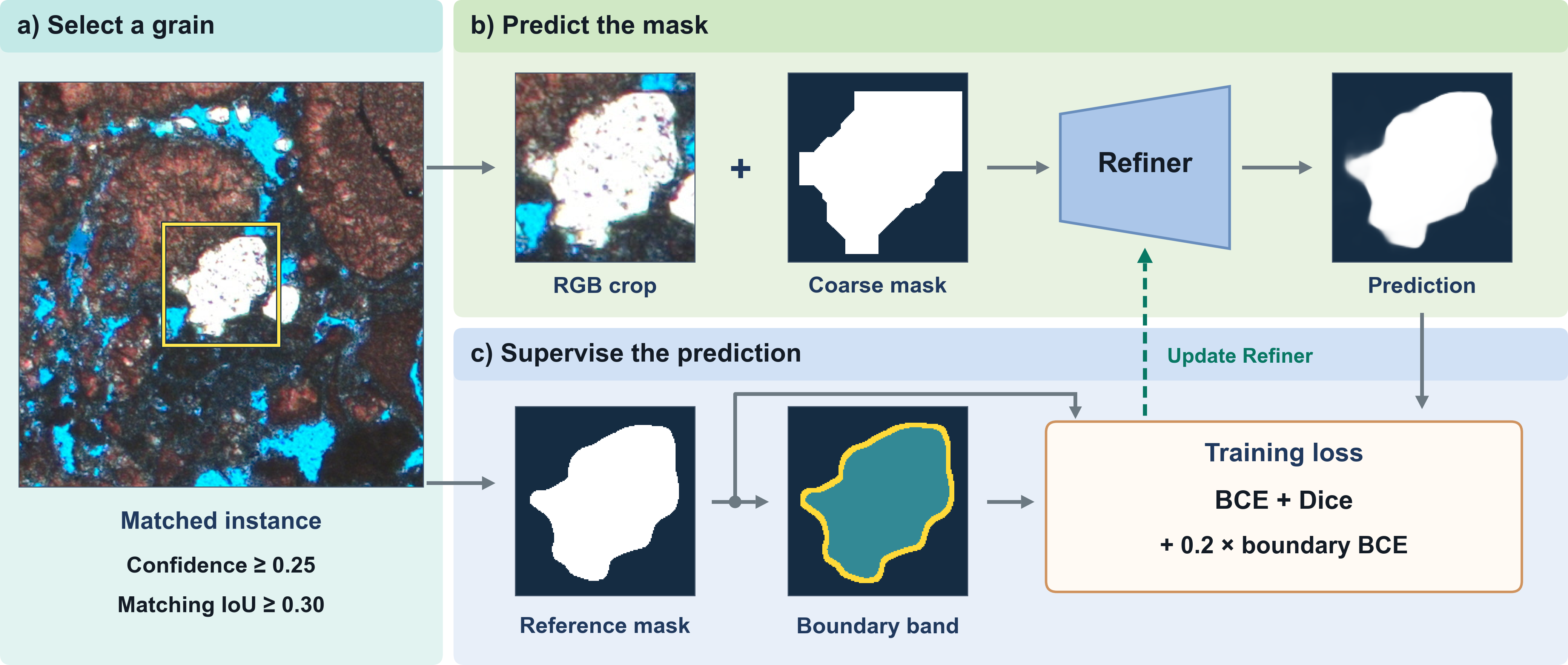}
\caption{Refiner training. (a) Selection of a predicted grain matched to an annotation. The yellow box marks the crop. (b) Prediction of the refined mask from the RGB crop and coarse mask. (c) Loss calculation using the reference mask and the boundary band shown in yellow. The dashed green arrow indicates the parameter update.}\label{fig6}
\end{figure}

We construct one training sample per grain. As shown in Figure~\ref{fig6}a, we generate coarse masks with an existing YOLO-seg model, retain predictions with a confidence score of at least 0.25, and match them to annotated instances in the same field of view using an intersection over union (IoU) threshold of 0.30.

For each matched grain, we crop the RGB image, coarse mask, and reference mask at identical coordinates. Even when the crop contains several neighboring grains, only the coarse mask of the target grain enters Refiner as the fourth channel. In Figure~\ref{fig6}b, the upper right corner of the coarse mask forms a right angle. The refined contour follows the curved grain boundary in the original image more closely.

We supervise the prediction with the reference mask of the same grain (Figure~\ref{fig6}c). Boundary pixels account for only a small fraction of the crop. To give them more weight during training, we supplement the standard mask loss with an additional loss over a band along the boundary of the reference mask. The training objective for Refiner is

\begin{equation}
\mathcal{L}=\mathcal{L}_{\mathrm{BCE}}+\mathcal{L}_{\mathrm{Dice}}+\lambda\mathcal{L}_{\mathrm{Boundary}}
\end{equation}
\noindent where \(\mathcal{L}_{\mathrm{BCE}}\) and \(\mathcal{L}_{\mathrm{Dice}}\) denote the binary cross-entropy and Dice losses, respectively, and \(\mathcal{L}_{\mathrm{Boundary}}\) is the binary cross-entropy loss computed within the boundary band. We obtain the band by subtracting the eroded reference mask from the dilated reference mask, using a 5~\(\times\)~5 structuring element for both operations. We set \(\lambda\) to 0.2 in all experiments.

During this stage of training, we update only the parameters of Refiner. If either dimension of a crop exceeds 512 pixels, we train on tiles at native resolution with a 64-pixel overlap between adjacent tiles. We exclude zero-padded regions from the loss calculation.

At inference, the fully convolutional architecture of Refiner accommodates grain images of different sizes. To preserve grain geometry, we batch crops dynamically at native resolution (Figure~\ref{fig5}c). We downsample a crop proportionally only if its longer side exceeds the threshold \(S_{\max}\) (512 pixels). A preset pixel budget per batch determines the number of instances in each batch. We add zeros along the right and bottom edges of each crop so that all crops in the batch have the same dimensions, with both width and height divisible by 8. Finally, we remove the padding, restore each mask to the original crop dimensions, and map it back to the original image using the crop coordinates.

\subsection{Few-shot domain adaptation with CoLoRA}\label{sec:colora}
\begin{figure}[!htbp]
\centering
\includegraphics[width=0.95\linewidth,height=.81\textheight,keepaspectratio]{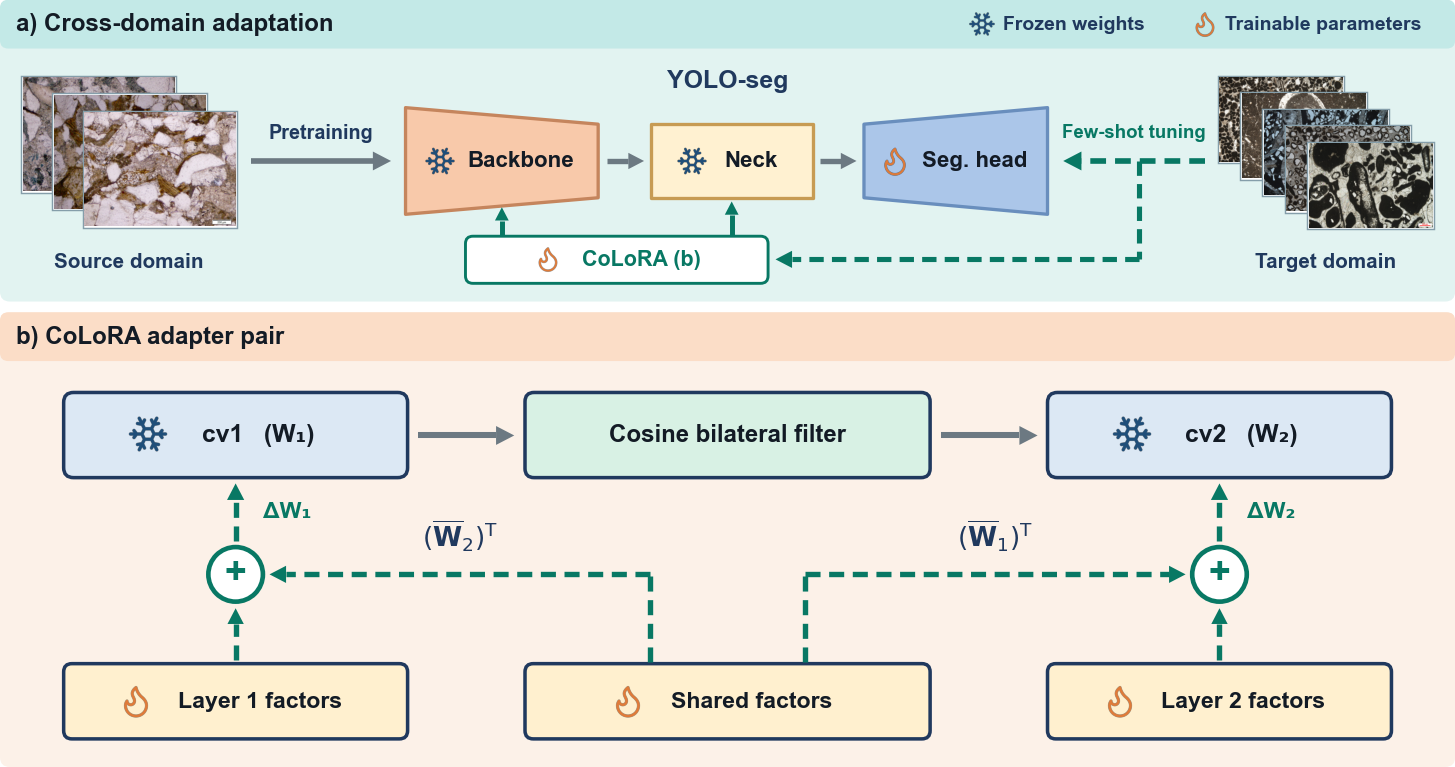}
\caption{Few-shot domain adaptation in MineralPose. (a) Domain adaptation with CoLoRA. (b) Low-rank adaptation of two adjacent convolutional layers. Snowflakes denote frozen weights and flames denote trainable parameters.}\label{fig7}
\end{figure}

Conventional approaches to domain shift typically require annotating data from the new domain and retraining the model at scale on both new and original training data. This allows the model to adapt to the new distribution while mitigating catastrophic forgetting. Thin-section images from the same well interval, or different fields of view from a single whole-slide scan, often share similar visual characteristics. We exploit this consistency by combining correlated low-rank adaptation for convolutional networks (CoLoRA)~\cite{r29} with a human-in-the-loop workflow. Manually correcting the predictions for a few representative thin-section images allows rapid adaptation to a new study area at low computational cost (Figure~\ref{fig7}a).

Originally developed for Transformers, LoRA~\cite{r28} enables parameter-efficient fine-tuning by applying independent low-rank updates to the weights of each layer. Adjacent layers in convolutional networks are often strongly correlated, and independent updates make limited use of these dependencies. CoLoRA~\cite{r29} links the parameters of adjacent convolutional layers through shared low-rank factors. The pretrained weights of each layer guide adaptation in its neighbor, while each layer retains an independent update.

In the backbone and feature fusion network (neck) of YOLO26-seg, we form a CoLoRA adaptation pair from two consecutive ungrouped convolutional layers (cv1 and cv2) with matching channel dimensions within a Bottleneck module (Figure~\ref{fig7}b). We set the total rank of each pair to one eighth of the number of hidden channels and divide it equally between the shared and layer-specific components. For each layer, we project the shared low-rank component through the frozen weights of the adjacent layer and combine it with the layer-specific component. The resulting weight increments for the two layers are

\begin{align}
\Delta W_1&=\alpha_1\overline{W}_2^{\mathsf T}B_s A_s+\beta_1B_1A_1\\
\Delta W_2&=\alpha_2B_s A_s\overline{W}_1^{\mathsf T}+\beta_2 B_2 A_2
\end{align}
\noindent where \(W_1\) and \(W_2\) are the frozen pretrained weights of the two convolutional layers, and \(\overline{W}_1\) and \(\overline{W}_2\) are the corresponding weight matrices obtained by averaging over the spatial dimensions of the convolution kernels. The superscript \(\mathsf T\) denotes matrix transposition. The two layers share the low-rank factors \(A_s\) and \(B_s\), whereas \(A_i\) and \(B_i\) are the low-rank factors specific to layer \(i\). The corresponding normalization coefficients are \(\alpha_i\) and \(\beta_i\).

Each weight increment thus combines a shared update across layers and an independent update within the layer. The shared update draws on the pretrained weights of the neighboring layer, while the independent update allows each layer to adapt to features of the new domain. We broadcast the weight increment over the spatial dimensions of the convolution kernel and add it to the original weights, giving \(W'_i=W_i+\Delta W_i\). We also insert a parameter-free cosine bilateral filter after the first convolutional layer of each pair to expand the local receptive field while preserving grain boundaries.

\FloatBarrier

\section{Experiments}\label{sec:exp}

\subsection{Model improvement and training data scale}\label{sec:scale}
\begin{figure}[H]
\centering
\includegraphics[width=0.93\linewidth,height=.81\textheight,keepaspectratio]{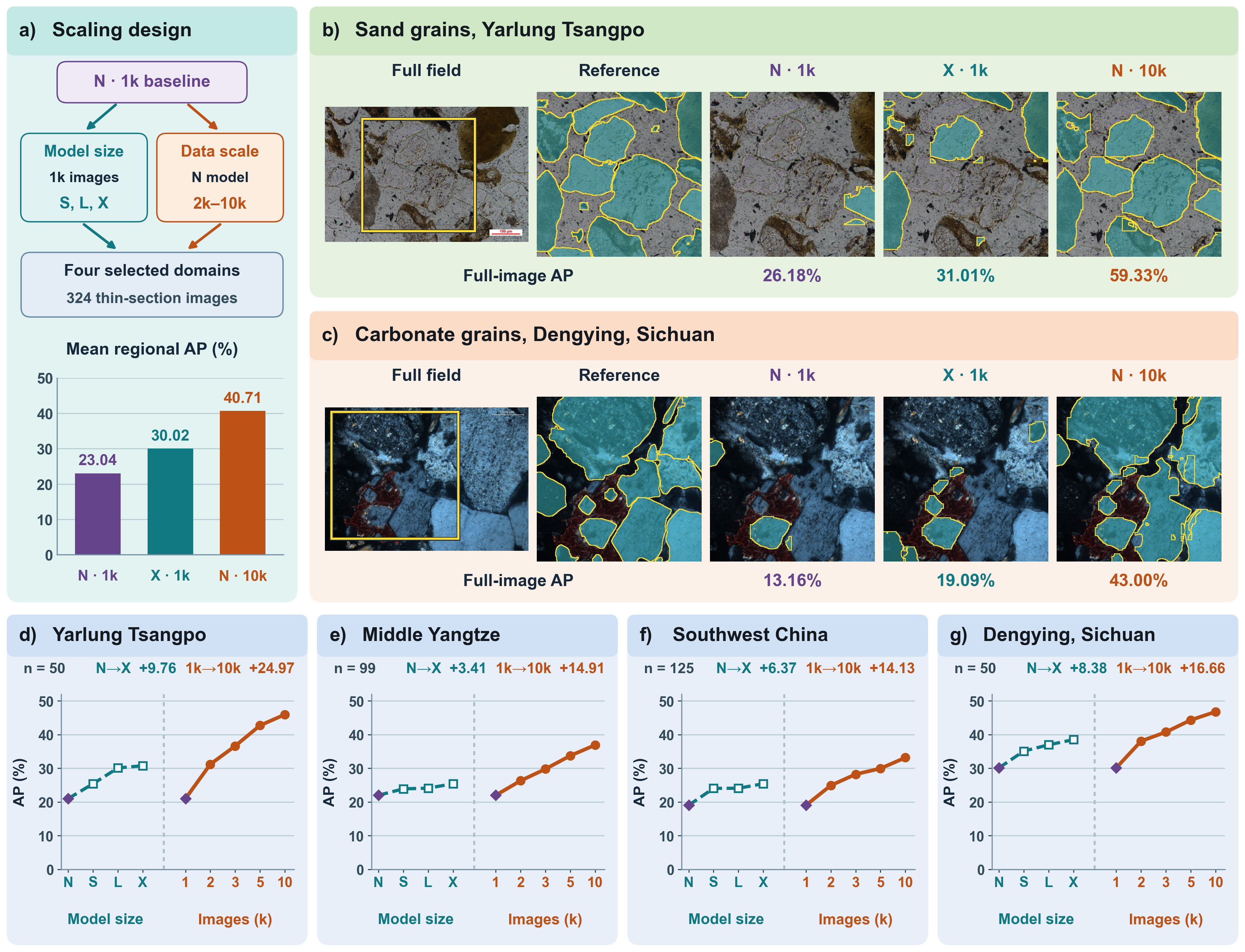}
\caption{Effects of training set size and model improvement on four selected sources. (a) Across the four sources (324 images), mean mask AP was 23.04\% for N\textperiodcentered{}1k, 30.02\% for X\textperiodcentered{}1k, and 40.71\% for N\textperiodcentered{}10k. (b, c) Yellow boxes mark the enlarged regions. Cyan shading indicates masks and yellow lines mark their boundaries. AP was computed on each full image. (d--g) Teal curves show the effect of increasing model capacity, and orange curves show the effect of increasing training set size. Purple diamonds mark the common baseline. Panels (d) and (g) show the largest gains among the four sources as the training set for N grew from 1,000 to 10,000 images.}\label{fig8}
\end{figure}

We designed two controlled experiments to compare the effects of training set size and model capacity on generalization across data sources (Figure~\ref{fig8}a). In the first experiment, we varied model capacity as a proxy for architectural improvements. We trained the N, S, L, and X variants on the same 1,000 thin-section images from Mineral-Inst. The four models had 3.05, 11.43, 31.37, and 70.48 million parameters, respectively. The largest model thus had 23.1 times as many parameters as the smallest.

In the second experiment, we held the architecture fixed at N and progressively expanded the training set from 1,000 to 2,000, 3,000, 5,000, and 10,000 images drawn from the same sources. Both experiments shared a baseline, the N model trained on 1,000 images.

We trained each configuration independently from random initialization for 100 epochs using stochastic gradient descent (SGD), a batch size of 4, and a random seed of 42. We evaluated the weights from epoch 100. To measure segmentation performance, we computed mask average precision (AP) at ten mask intersection-over-union (IoU) thresholds from 0.50 to 0.95 in increments of 0.05 and averaged the ten values.

For cross-domain evaluation, we used 713 thin-section images containing 96,837 reference instances from 13 independent ScienceDB sources held out of both training and validation. These sources included Permian sandstones containing volcanic rock fragments from southwestern China (Southwest China)~\cite{r36}, Mesozoic sandstones containing metamorphic rock fragments from the Middle Yangtze region (Middle Yangtze)~\cite{r37}, Carboniferous--Permian limestones of the Taiyuan Formation on the southern margin of the North China Block (Taiyuan Fm., North China)~\cite{r38}, and mid-Cretaceous rocks of the Langshan Formation in the northern Lhasa terrane (Langshan Fm., Tibet)~\cite{r39}.

We also included Sinian carbonates of the Dengying Formation on the northwestern margin of the Upper Yangtze region (Dengying, Sichuan)~\cite{r40}, Middle Triassic carbonates of the Leikoupo Formation in central Sichuan (Leikoupo Fm.)~\cite{r41}, Middle Devonian rocks of the Guanwushan Formation in the northwestern Sichuan Basin (Guanwushan Fm.)~\cite{r42}, and Early Triassic carbonates of the Feixianguan Formation on the northwestern margin of the Upper Yangtze region (Feixianguan Fm.)~\cite{r43}.

The remaining sources comprised Late Ordovician carbonates from northwestern Tarim and South China (Late Ordovician carbonates)~\cite{r44}, Cretaceous siliciclastic rocks from the north-central Lhasa terrane in Tibet (Lhasa terrane clastics)~\cite{r45}, Early to Middle Jurassic rocks of the Tibetan Tethys Himalaya (Jurassic, Tethys Himalaya)~\cite{r46}, sand grains from the Yarlung Tsangpo River in Tibet (Yarlung Tsangpo)~\cite{r47}, and Late Cretaceous to early Paleogene carbonates from the Himalaya in southern Tibet (Southern Tibet carbonates)~\cite{r48}.

Together, these sources span a broad range of lithologies, geological ages, and geographic settings. Table~\ref{tab1} reports mask AP for each source. N\textperiodcentered{}1k denotes the N model trained on 1,000 images, and \(n\) is the number of evaluation images. We gave each source equal weight when computing mean AP.

\begin{table}[H]
\caption{Mask AP (\%) by data source, model size, and training set size.}\label{tab1}
\centering
\fontsize{8.7}{10.7}\selectfont
\setlength\tabcolsep{2pt}
\begin{tabular*}{\linewidth}{@{\extracolsep{\fill}}lrrrrrrrrr@{}}
\toprule
& & \multicolumn{4}{c}{Model improvement (1k images)} & \multicolumn{4}{c}{Data scale (N model)} \\
\cmidrule(lr){3-6}\cmidrule(l){7-10}
Data source & \(n\) & N\,$\cdot$\,1k & S\,$\cdot$\,1k & L\,$\cdot$\,1k & X\,$\cdot$\,1k & N\,$\cdot$\,2k & N\,$\cdot$\,3k & N\,$\cdot$\,5k & N\,$\cdot$\,10k\\
\midrule
Yarlung Tsangpo & 50 & 21.01 & 25.41 & 30.09 & 30.77 & 31.20 & 36.62 & 42.72 & \textbf{45.97}\\
Dengying, Sichuan & 50 & 30.13 & 35.11 & 36.97 & 38.51 & 38.08 & 40.76 & 44.34 & \textbf{46.79}\\
Middle Yangtze & 99 & 22.00 & 23.90 & 24.11 & 25.41 & 26.30 & 29.78 & 33.74 & \textbf{36.91}\\
Feixianguan Fm. & 50 & 24.24 & 28.71 & 28.38 & 28.40 & 30.87 & 33.34 & 35.13 & \textbf{38.93}\\
Late Ordovician carbonates & 50 & 6.46 & 10.56 & 11.55 & 12.63 & 12.72 & 15.67 & 19.19 & \textbf{21.05}\\
Southwest China & 125 & 19.04 & 24.05 & 24.07 & 25.41 & 24.91 & 28.24 & 29.95 & \textbf{33.17}\\
Guanwushan Fm. & 50 & 15.21 & 17.47 & 20.18 & 20.72 & 19.10 & 22.19 & 27.06 & \textbf{29.14}\\
Lhasa terrane clastics & 50 & 19.77 & 23.94 & 24.69 & 25.37 & 24.52 & 27.23 & 30.12 & \textbf{31.76}\\
Southern Tibet carbonates & 50 & 9.46 & 13.13 & 14.01 & 14.81 & 14.11 & 15.88 & 16.53 & \textbf{18.23}\\
Taiyuan Fm., North China & 32 & 12.62 & 13.98 & 15.26 & 15.23 & 15.17 & 17.69 & 18.33 & \textbf{21.26}\\
Leikoupo Fm. & 50 & 7.37 & 10.17 & 11.25 & 11.45 & 9.66 & 11.10 & 14.52 & \textbf{15.43}\\
Jurassic, Tethys Himalaya & 50 & 8.27 & 11.52 & 12.57 & 12.51 & 10.52 & 13.41 & 14.71 & \textbf{15.52}\\
Langshan Fm., Tibet & 7 & 5.87 & 6.16 & 6.47 & 6.70 & 5.40 & 5.85 & 7.02 & \textbf{7.73}\\
\midrule
\textbf{Unweighted mean} & \textbf{713} & \textbf{15.50} & \textbf{18.78} & \textbf{19.97} & \textbf{20.61} & \textbf{20.20} & \textbf{22.91} & \textbf{25.64} & \textbf{27.84}\\
\bottomrule
\end{tabular*}
\end{table}

\clearpage
At a fixed number of training epochs, expanding the training set produced a larger gain in cross-domain performance than increasing model capacity. With 1,000 training images, increasing model size from N to X raised mean mask AP from 15.50\% to 20.61\%, a gain of 5.11 percentage points. Training N on 10,000 images raised mean AP to 27.84\%. This gain of 12.34 percentage points was about 2.4 times the gain from increasing model capacity (Figure~\ref{fig9}).

With 2,000 training images, N outperformed X\textperiodcentered{}1k on 4 of the 13 held-out sources. With 3,000 images, N outperformed X\textperiodcentered{}1k on 11 sources and achieved a mean AP of 22.91\%, compared with 20.61\% for X\textperiodcentered{}1k. With 5,000 training images, N outperformed X\textperiodcentered{}1k on all 13 held-out sources.

\begingroup
\setlength{\intextsep}{6pt}
\begin{figure}[H]
\centering
\includegraphics[width=\linewidth]{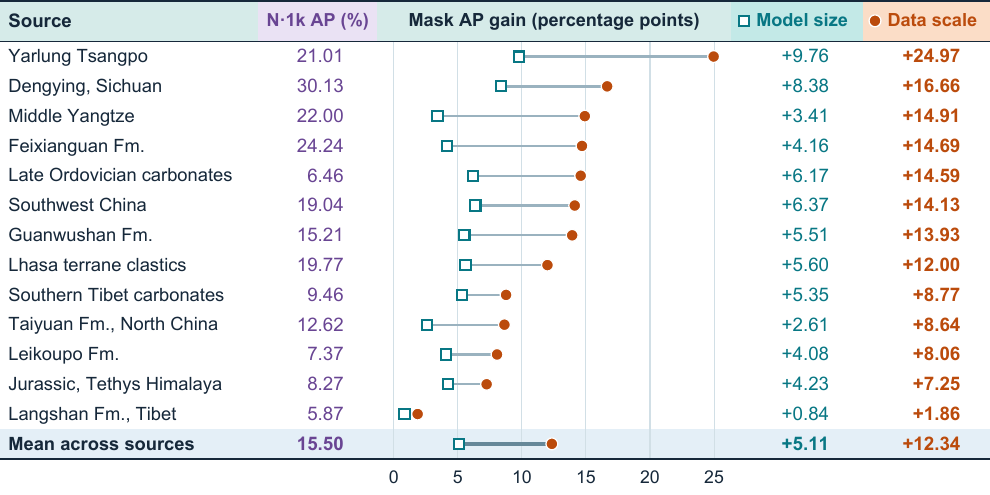}
\caption{Gains in mask AP across 13 held-out sources relative to the N model trained on 1,000 images. Open teal squares show the gain from increasing model size from N to X on the same training set. Orange circles show the gain from increasing the training set for N to 10,000 images. Sources are ordered by decreasing gain from the larger training set. All gains are in percentage points.}\label{fig9}
\end{figure}
\endgroup

\subsection{Effect of training set size across segmentation architectures}\label{sec:arch}
To test whether different instance segmentation architectures benefited from additional training data, we compared MineralPose with the two-stage Mask R-CNN~\cite{r49}, the query-based Mask2Former~\cite{r50}, and StarDist, which represents objects as star-convex polygons~\cite{r51}. To limit the influence of model size, we adjusted channel counts and feature dimensions so that each model had approximately 6.6 million parameters. Mask R-CNN and Mask2Former used a ResNet-18 backbone with half the standard number of channels. StarDist used a lightweight U-Net to predict radial distances in 32 directions.

We selected 1,000 training fields of view from Mineral-Inst and expanded the set to 2,000, increasing the number of sources from 57 to 64. At each scale, all four models used the same training samples. We trained each configuration independently for 100 epochs with 640~\(\times\)~640 pixel inputs, the AdamW optimizer, a batch size of 16, and a random seed of 42.

We evaluated the weights from epoch 100 on the same 200 validation images. No parent image contributed to both the training and validation sets. The resized validation images contained 29,809 reference instances. We computed mask AP as described in Section~\ref{sec:scale}, imposing no additional limit on the number of predictions per image during scoring. We computed precision and recall by one-to-one matching at IoU \(\geq\) 0.50 and averaged boundary F1 over matched grains with a one-pixel tolerance.

\begin{table}[H]
\caption{Segmentation performance (\%) and training time (min) for four models at two training set sizes.}\label{tab2}
\centering
\small\setlength\tabcolsep{2pt}
\begin{tabular*}{\linewidth}{@{\extracolsep{\fill}}lrrrrrrr@{}}
\toprule
Model & Samples & AP & AP$_{50}$ & Precision & Recall & Boundary F1 & Time\\
\midrule
MineralPose & 1,000 & \textbf{33.56} & \textbf{54.05} & 58.24 & \textbf{65.44} & \textbf{81.09} & \textbf{27.18}\\
Mask R-CNN & 1,000 & 20.49 & 36.00 & 50.11 & 45.09 & 68.86 & 68.80\\
StarDist & 1,000 & 19.02 & 40.48 & \textbf{58.34} & 52.23 & 59.47 & 42.08\\
Mask2Former & 1,000 & 0.38 & 0.59 & 4.63 & 2.17 & 28.23 & 211.28\\
\midrule
MineralPose & 2,000 & \textbf{37.30} & \textbf{59.64} & 61.99 & \textbf{69.20} & \textbf{82.13} & \textbf{53.89}\\
Mask R-CNN & 2,000 & 24.74 & 41.73 & 55.02 & 49.59 & 71.38 & 151.08\\
StarDist & 2,000 & 24.00 & 47.45 & \textbf{65.09} & 57.13 & 64.75 & 82.71\\
Mask2Former & 2,000 & 7.63 & 16.89 & 19.53 & 34.21 & 52.25 & 337.35\\
\bottomrule
\end{tabular*}
\end{table}

When the training set expanded from 1,000 to 2,000 fields of view, all four segmentation architectures benefited (Table~\ref{tab2} and Figure~\ref{fig10}a): mask AP rose by 3.74, 4.25, and 4.99 percentage points for MineralPose, Mask R-CNN, and StarDist, respectively, while Mask2Former improved from 0.38\% to 7.63\%. At both training set sizes, MineralPose achieved not only the highest mask AP, AP\(_{50}\), recall, and boundary F1 among the four models of comparable size, but also the shortest training time (Figure~\ref{fig10}b). Faster training updates effectively shorten the turnaround interval between incorporating new annotations and deploying the updated model for the next round of annotation.

\begingroup
\setlength{\intextsep}{8pt}
\begin{figure}[H]
\centering
\includegraphics[width=0.89\linewidth,height=.81\textheight,keepaspectratio]{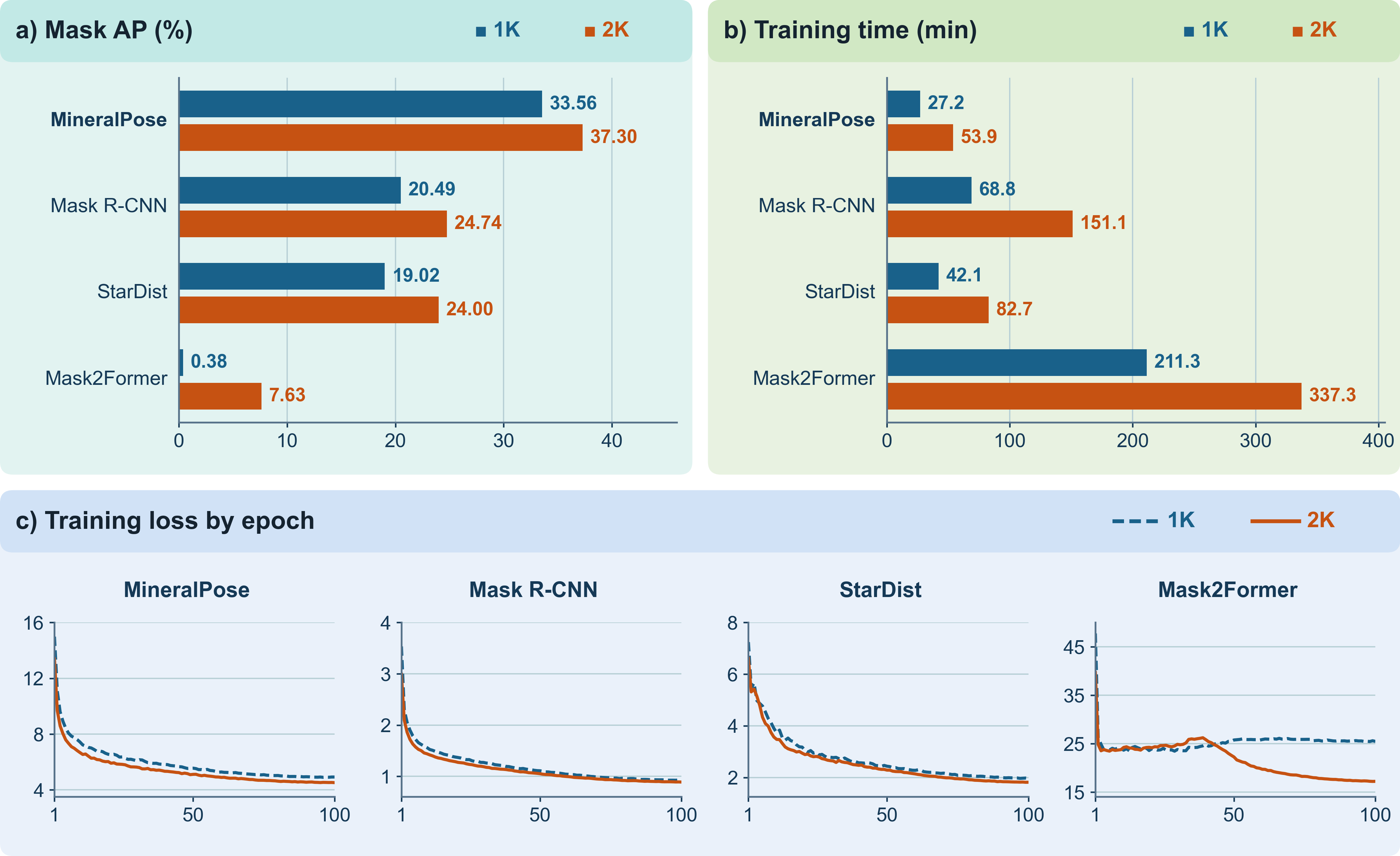}
\caption{Segmentation performance and training time for four instance segmentation models at two training set sizes. (a) Mask AP. (b) Cumulative training time over 100 epochs. (c) Training loss by epoch for each model. Blue and orange indicate 1,000 and 2,000 training fields of view, respectively.}\label{fig10}
\end{figure}
\endgroup

\subsection{Effect of training data diversity on cross-domain generalization}\label{sec:diversity}
Even with the same number of training images, thin-section images from different study areas can differ substantially in lithology, mineral composition, grain morphology, and diagenetic features. We therefore investigated the effect of training data diversity on cross-domain generalization from two perspectives: lithological composition and image visual features.

First, we fixed the training set size at 2,000 images and constructed five training sets with clastic-to-carbonate ratios of 100:0, 75:25, 50:50, 25:75, and 0:100, each containing approximately 229,000 grain instances. Following the training configuration of the N model in Section~\ref{sec:scale}, we selected 25 thin-section images each from clastic, carbonate, metamorphic, and igneous rocks for testing, totaling 100 images with 15,965 reference instances. None of the test images or their parent sample groups participated in training or validation, although 17 metamorphic rock images shared data sources with part of the training set.

\begingroup
\setlength{\intextsep}{5pt}
\begin{figure}[H]
\centering
\includegraphics[width=0.83\linewidth,height=.81\textheight,keepaspectratio]{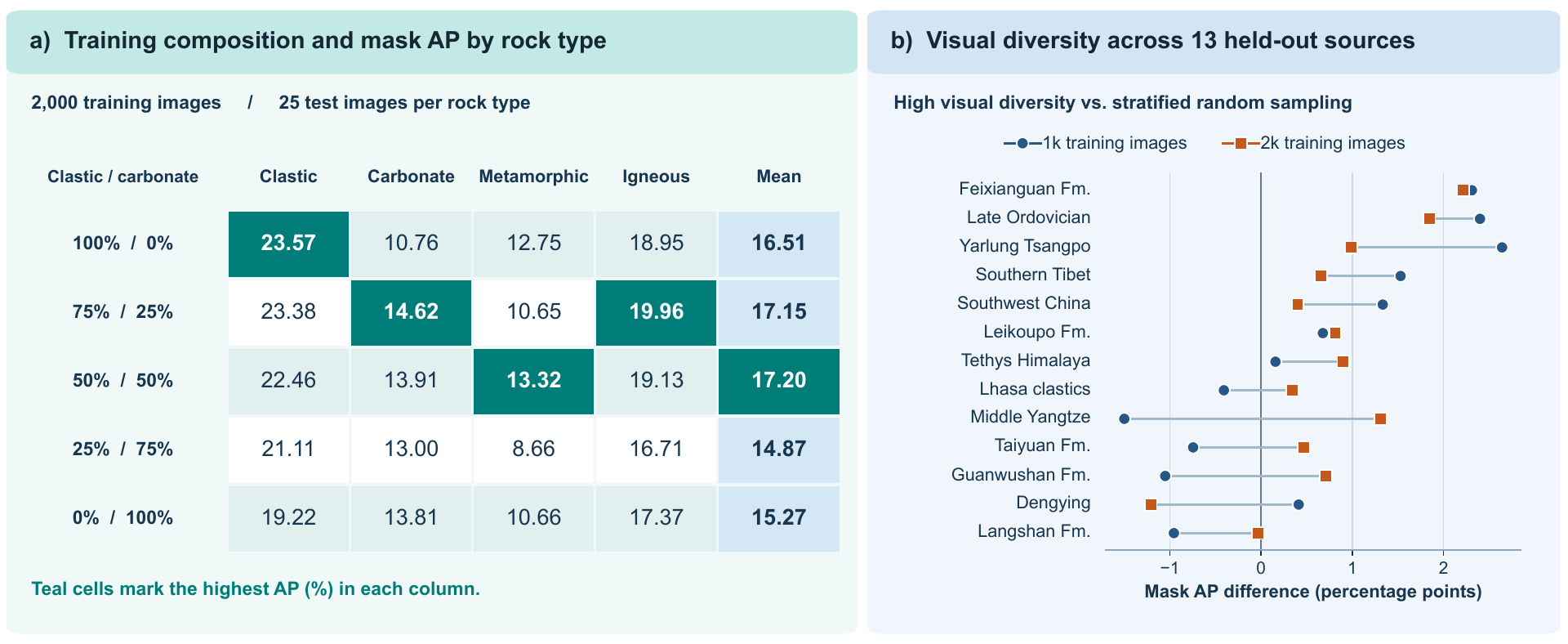}
\caption{Effect of training data diversity on grain instance segmentation. (a) Mask AP across four rock types under different training lithology ratios. (b) Mask AP gains of high-diversity sampling over stratified random sampling across the 13 held-out sources, with blue circles and orange squares corresponding to 1,000 and 2,000 training images, respectively.}\label{fig11}
\end{figure}
\endgroup

We computed mask AP separately for each of the four rock types and took the arithmetic mean. Models trained exclusively on clastic or carbonate rocks achieved mean APs of 16.51\% and 15.27\%, respectively. When the two rock types were mixed in equal proportions, the mean AP reached 17.20\%, close to the 17.15\% achieved by the 75:25 group (Figure~\ref{fig11}a). Across the 13 independent test sources from Section~\ref{sec:scale}, the 75:25 group achieved the highest mean AP at 21.99\%, exceeding the two single-lithology groups by 2.33 and 2.07 percentage points, respectively. Grain textures and imaging characteristics also vary within the same lithology. To quantify this visual diversity, we extracted features from the training images using a pretrained DINOv3 model~\cite{r52}, reduced their dimensionality to 50 via principal component analysis (PCA), and partitioned the images into 160 visual feature clusters using K-means clustering. We measured the visual diversity of a training set by the effective number of clusters:
{\setlength{\abovedisplayskip}{5pt}\setlength{\belowdisplayskip}{5pt}\begin{equation}
D_{\mathrm{eff}} = \exp\!\left(-\sum_{i=1}^{K} p_{i} \ln p_{i}\right)
\end{equation}}
\noindent where \(K\) is the total number of feature clusters and \(p_i\) is the proportion of training images belonging to the \(i\)-th cluster. A training set covering more feature clusters with a more balanced distribution yields a larger effective number of clusters.

Keeping the sampling quotas across the 41 data sources and polarization types fixed and the total number of grain instances approximately consistent, we compared low-diversity sampling, stratified random sampling, and high-diversity sampling at training set sizes of 1,000 and 2,000 images. Across the 13 held-out sources, the high-diversity group achieved mean APs of 16.02\% and 20.91\%, outperforming stratified random sampling by 0.52 and 0.72 percentage points, respectively. When the training set contained 2,000 images, the high-diversity group achieved higher AP on 11 of the 13 sources (Figure~\ref{fig11}b).

These results demonstrate that training data scale and diversity jointly influence cross-domain generalization. At the same sample scale, covering a wider range of lithologies, grain textures, and imaging conditions effectively enhances model generalization in unseen study areas, providing experimental support for continually introducing diverse thin-section samples during iterations of the data flywheel.

\subsection{Effect of initial training set size on few-shot adaptation}\label{sec:fewshot}
When we begin annotating a new domain, the model may struggle with features that recur across many images. We manually correct the predicted masks for a small set of representative thin-section images and fine-tune the model on these examples. To examine how the size of the initial training set affects adaptation, we used the N models trained in Section~\ref{sec:scale} on 1,000, 2,000, 5,000, and 10,000 images as the coarse segmentation network in MineralPose, denoted as 1k, 2k, 5k, and 10k, respectively. We evaluated few-shot adaptation across nine target domains.

We evaluated model performance across nine target domains held out from the initial training and validation of the coarse segmentation network (Figure~\ref{fig12}). Among them, Domains A--C differ markedly in grain--background contrast and staining characteristics: in Domain A, grains and matrix exhibit subtle color differences and weak boundaries (Figure~\ref{fig12}a); Domain B consists of resin-impregnated thin sections in which intergranular regions appear predominantly blue-green (Figure~\ref{fig12}b); and Domain C comprises tiles from whole-slide scans showing light-colored grains against a dark background (Figure~\ref{fig12}c). The remaining six domains come from the ScienceDB sources in Section~\ref{sec:scale}~\cite{r38,r39,r41,r44,r46,r48} (Figure~\ref{fig12}d--i) and are dominated by carbonate rocks, generally displaying dark-gray or warm-brown tones with micritic matrix, stylolites, and bioclasts and ooids of diverse shapes and scales, presenting greater petrographic complexity and stronger visual domain shift than Domains A--C.

\begingroup
\setlength{\intextsep}{7pt}
\begin{figure}[H]
\centering
\includegraphics[width=0.98\linewidth,height=.81\textheight,keepaspectratio]{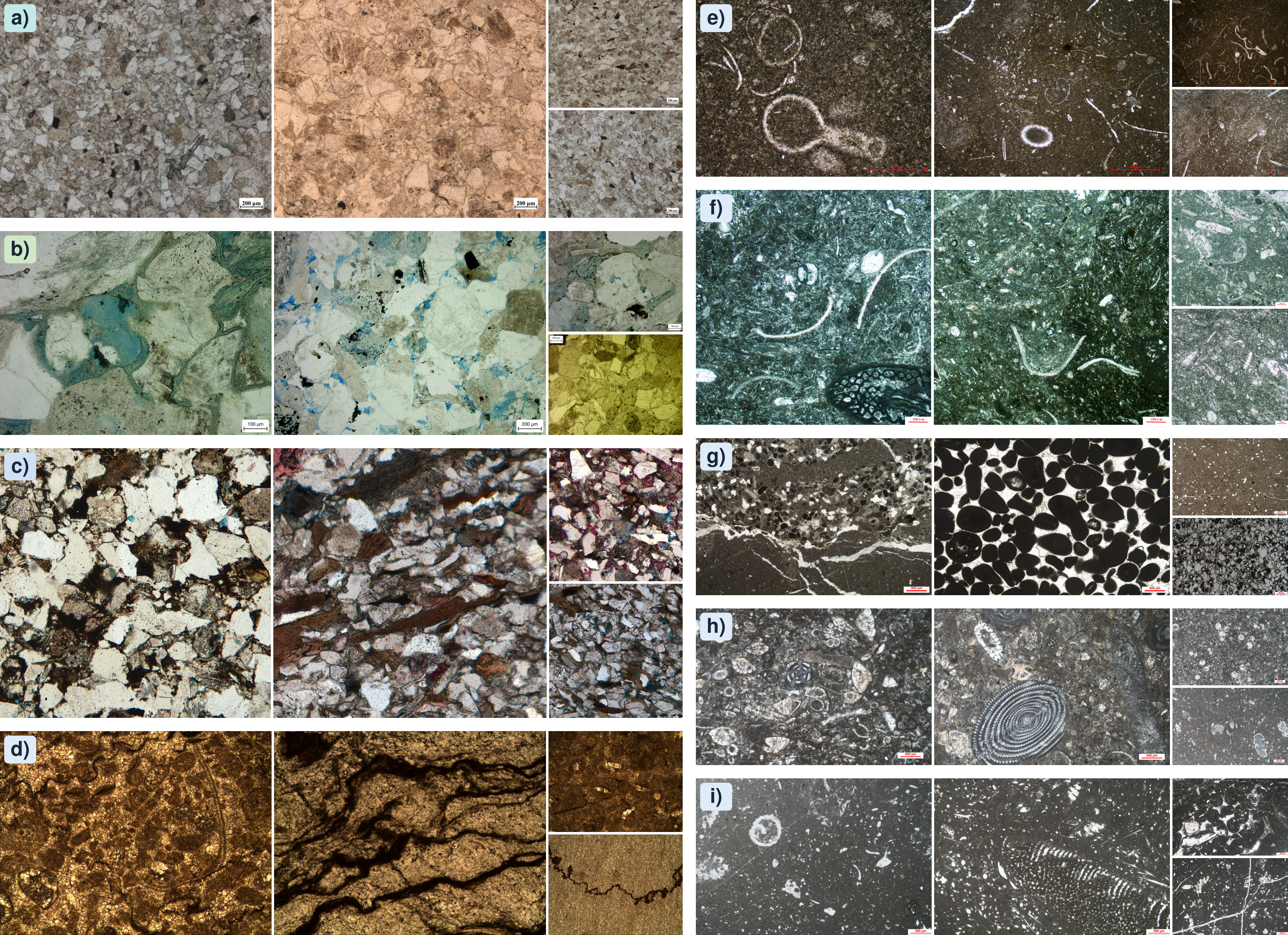}
\caption{Representative thin sections from the nine unseen target domains under plane-polarized light (each panel shows four test fields of view). (a--c) Domains A, B, and C; (d) Leikoupo Formation carbonates, Sichuan~\cite{r41}; (e) Late Ordovician carbonates~\cite{r44}; (f) Taiyuan Formation limestones, North China~\cite{r38}; (g) Early--Middle Jurassic rocks, Tethys Himalaya~\cite{r46}; (h) Southern Tibet carbonates~\cite{r48}; (i) Langshan Formation rocks, Tibet~\cite{r39}.}\label{fig12}
\end{figure}
\endgroup

We selected 10 images per target domain for fine-tuning. We reserved 8 additional images for validation in the Langshan Formation domain and 10 in each of the other eight domains. All four models used the same splits. We held out a further 359 images for independent evaluation against the available reference masks. Following Section~\ref{sec:colora}, we fine-tuned the coarse segmentation network with CoLoRA for 35 epochs using AdamW and a batch size of 2. We evaluated the full MineralPose pipeline at epochs 5, 10, 20, and 35. For each model and domain, we selected the checkpoint with the highest validation mask AP. Before and after fine-tuning, we used 640~\(\times\)~640 pixel inputs and a confidence threshold of 0.10. We computed mask AP as in Section~\ref{sec:scale}, retaining at most 500 predicted instances per image, and took the arithmetic mean of AP across the nine domains.

\begingroup
\setlength{\intextsep}{8pt}
\begin{figure}[H]
\centering
\includegraphics[width=0.96\linewidth,height=.81\textheight,keepaspectratio]{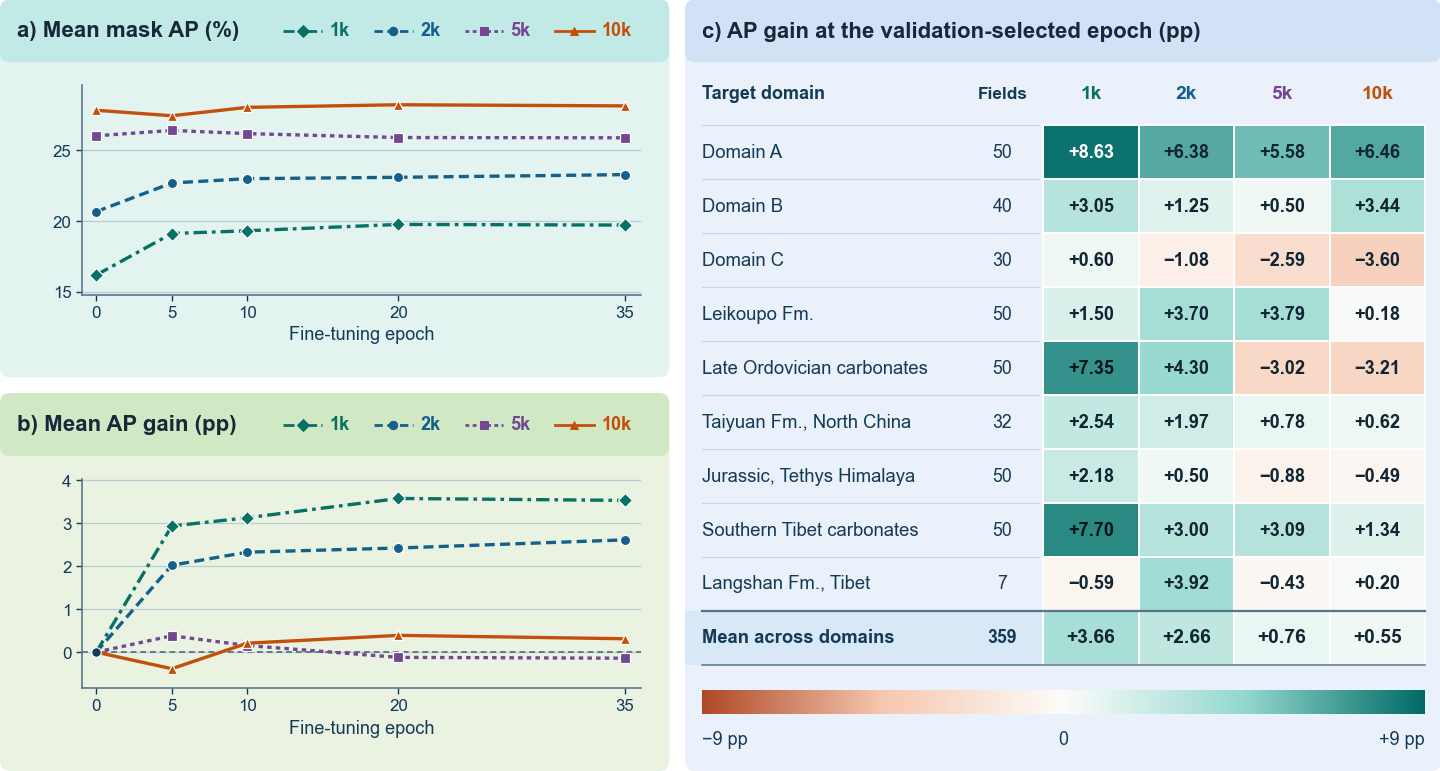}
\caption{Effect of initial training set size on few-shot adaptation. (a) Mean mask AP across the nine domains at each fine-tuning checkpoint. (b) Mean AP gain relative to performance before fine-tuning. (c) AP gain in percentage points on the independent evaluation images in each domain, using checkpoints selected on the validation sets.}\label{fig13}
\end{figure}
\endgroup

\begin{figure}[!htbp]
\centering
\includegraphics[width=1\linewidth,height=.81\textheight,keepaspectratio]{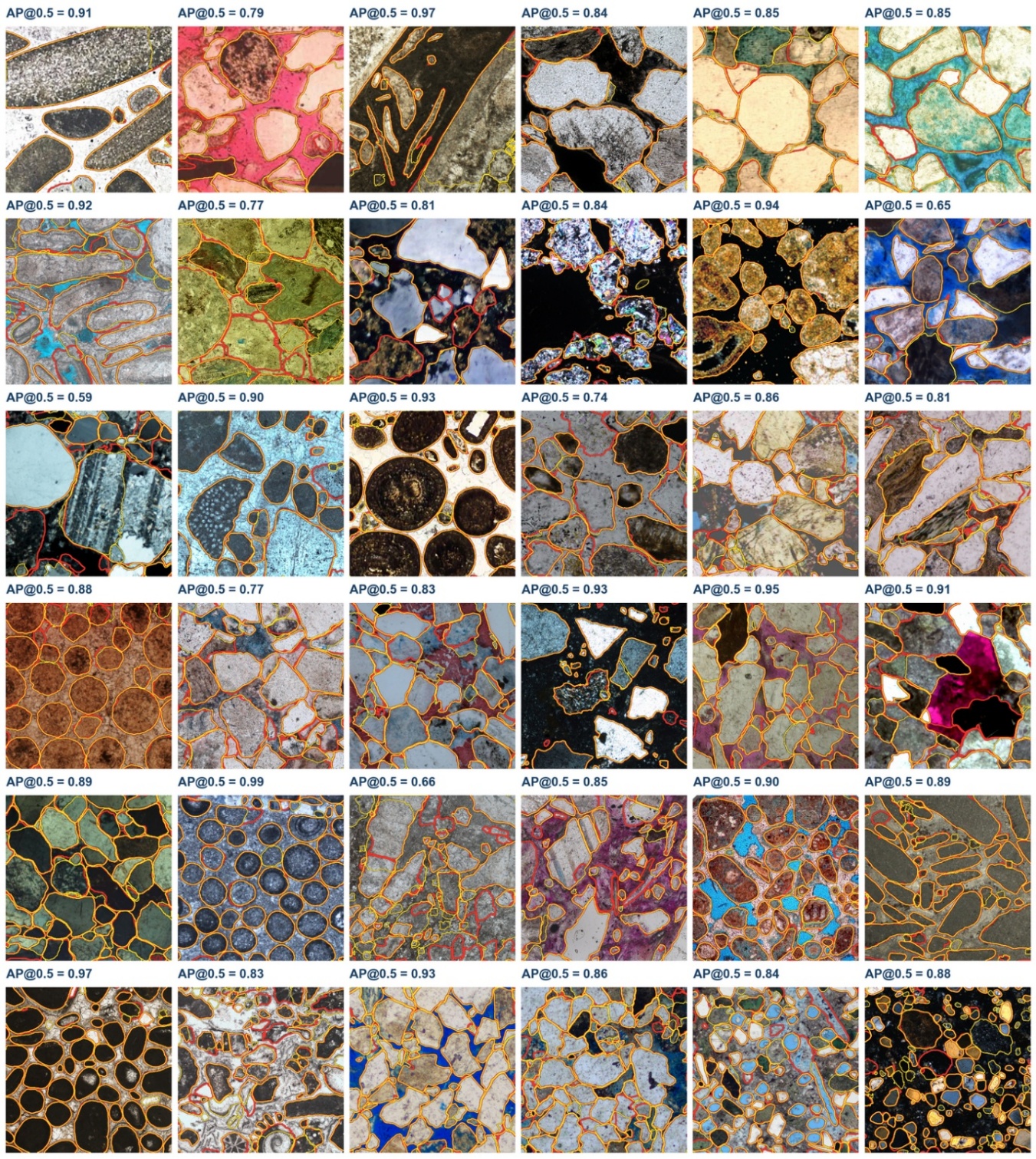}
\caption{Grain boundaries across 36 thin-section fields of view containing 1,371 reference grains. Red lines mark reference boundaries and yellow lines mark refined predicted boundaries. The value above each image is its mask AP at an IoU threshold of 0.50.}\label{fig14}
\end{figure}

The marginal gain from few-shot fine-tuning decreased markedly as the initial training set size increased (Figure~\ref{fig13}a,b). After 5 epochs of fine-tuning, the mean AP of the 1k, 2k, and 5k models rose by 2.93, 2.02, and 0.38 percentage points, respectively, whereas the 10k model declined by 0.39 percentage points; by epoch 35, the 1k model exceeded the 10k model in AP gain across all nine domains. Using the optimal checkpoints selected on the validation sets, all four models improved in mean AP (Figure~\ref{fig13}c): the 1k model rose from 16.18\% to 19.84\% (+3.66 percentage points), the 2k model from 20.66\% to 23.32\% (+2.66 percentage points), the 5k model from 26.01\% to 26.77\% (+0.76 percentage points), and the 10k model from 27.82\% to 28.37\% (+0.55 percentage points). Although the 1k model achieved larger relative gains than the 10k model in seven domains, the 10k model still maintained the highest absolute AP after fine-tuning in eight domains. This indicates that domain-specific fine-tuning and expanding general-purpose training data are complementary across stages rather than substitutes: when the general model is still at an early stage with limited cross-regional performance, domain-specific fine-tuning can rapidly improve adaptation accuracy in a new study area using only a few corrected samples; subsequently incorporating the newly produced annotations into Mineral-Inst to update the general model further raises the performance ceiling across all study areas. Figure~\ref{fig14} compares the final model's predicted boundaries with reference annotations across a separate selection of thin-section fields of view.

\begin{figure}[H]
\centering
\includegraphics[width=0.94\linewidth,height=.81\textheight,keepaspectratio]{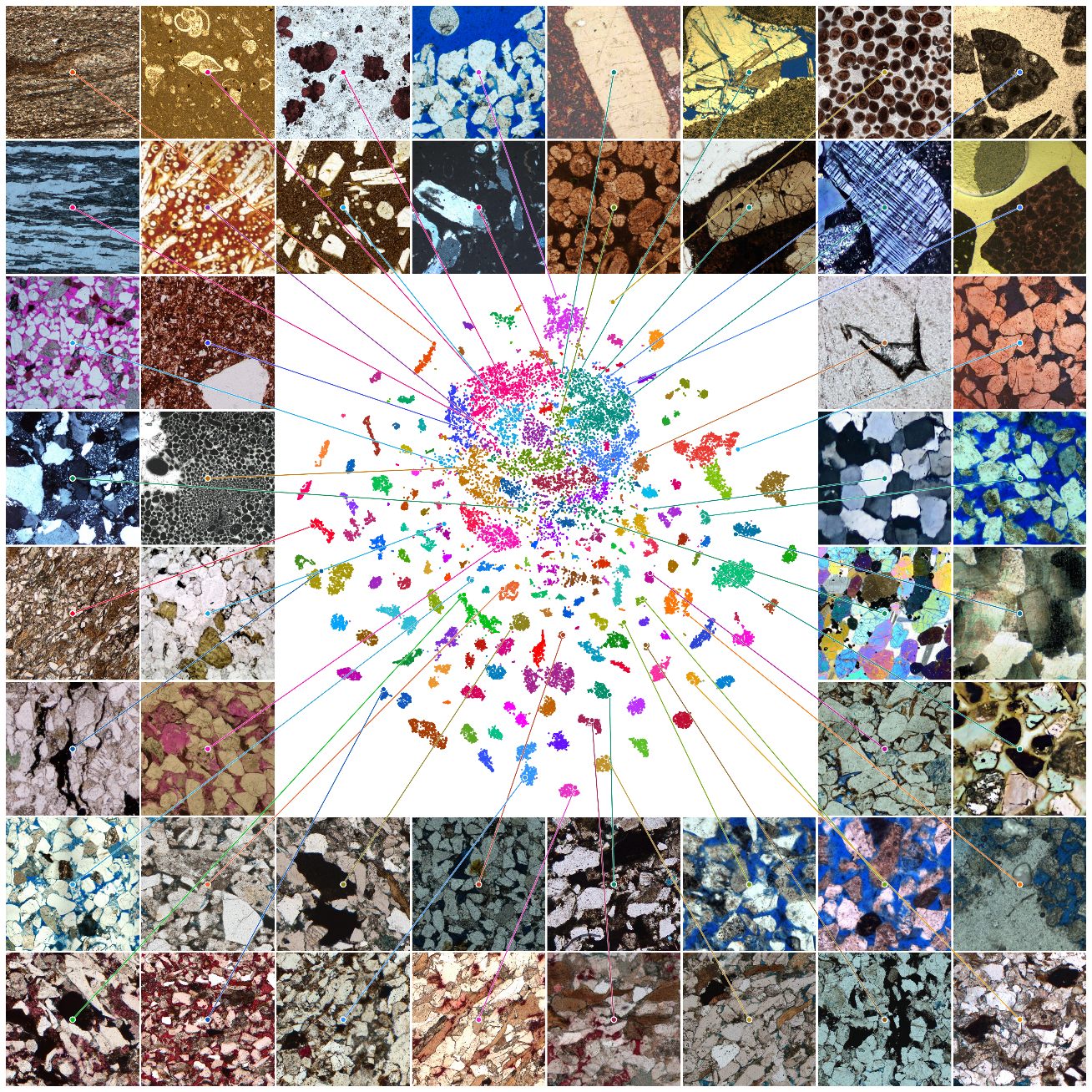}
\caption{Distribution of image features learned by the final MineralPose model. Each point represents one input field of view. The inputs include full images, tiles, and auxiliary samples such as synthetic images. Colors distinguish 160 local feature clusters and do not denote mineral classes. The surrounding panels show crops from 48 thin-section images drawn from 25 sources. Lines connect each crop to the corresponding point in the embedding.}\label{fig15}
\end{figure}

\clearpage
To visualize the image features learned by the final MineralPose model, we used the weights from large-scale training to extract features from each training field of view and 11,215 validation fields of view. For each of the three feature maps passed to the segmentation head, we applied global average pooling over the valid image region and normalized the resulting vector. We concatenated the three vectors into an 896-dimensional representation for each field of view. After reducing the dimensionality to 50 by principal component analysis, we constructed a weighted nearest-neighbor graph in feature space, identified local feature clusters with the Leiden algorithm, and projected the representations into two dimensions using t-SNE~\cite{r53} (Figure~\ref{fig15}). Thin-section images with similar grain shapes and textures tended to cluster locally in the embedding. Fields of view from 79 of the 85 sources spanned multiple clusters.

\clearpage

\section{Practical applications}\label{sec:app}
\begin{figure}[H]
\centering
\includegraphics[width=\linewidth]{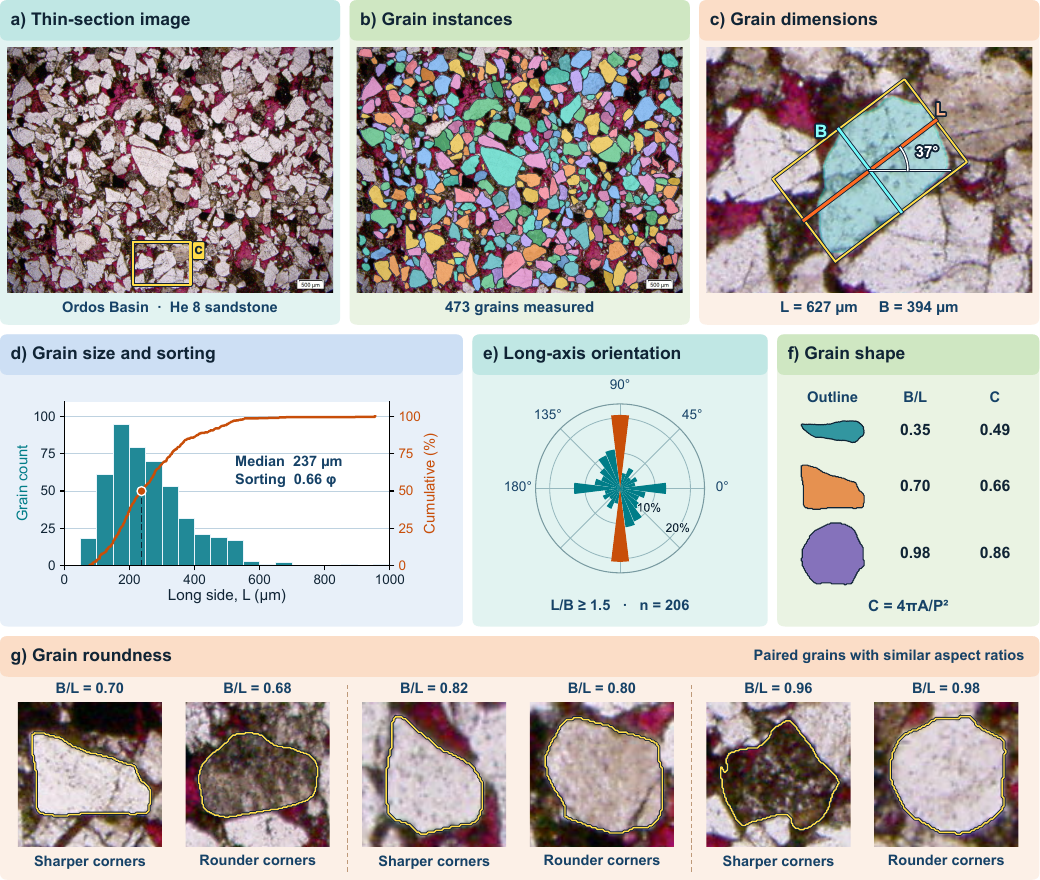}
\caption{Grain size, sorting, and shape in a sandstone thin section. (a, b) Original field of view and the 473 grains used in the analysis. (c) Long side \(L\), short side \(B\), and long-axis orientation of the minimum-area bounding rectangle. (d) Grain size distribution and cumulative frequency. (e) Rose diagram of long-axis orientations for grains with \(L/B \geq 1.5\), grouped into 15\(^{\circ}\) bins with the horizontal image axis at 0\(^{\circ}\). (f) Grain outlines scaled to the same long-side length, with their \(B/L\) ratios and circularities \(C\). (g) Three pairs of grains with similar aspect ratios. In each pair, the grain on the left is more angular than the grain on the right.}\label{fig16}
\end{figure}

Individual grain masks provide a basis for measuring the size, shape, and orientation of detrital grains in thin section~\cite{r1}. We illustrate the analysis with a sandstone thin section from the He 8 Member on the northeastern margin of the Ordos Basin~\cite{r54}. We fitted a minimum-area bounding rectangle to each grain segmented by MineralPose. Using the scale bar, we converted the length of its longer side to a grain size in the plane of the section (Figure~\ref{fig16}a--c). We excluded grains near the edge of the field of view, grains overlapping the scale bar, and grains in which stained pixels accounted for more than 30\% of the area. The remaining 473 grains had a median diameter of 237~\(\mu\mathrm{m}\). Fine and medium sand (125--500~\(\mu\mathrm{m}\)) together accounted for 85.6\% of these grains~\cite{r55}.

\clearpage
The count-based Folk--Ward sorting coefficient was 0.66~\(\varphi\), indicating moderately well-sorted sand~\cite{r4} (Figure~\ref{fig16}d). Among the 206 grains with a long-to-short axis ratio of at least 1.5, the most frequent long-axis orientation was 90\(^{\circ}\) \(\pm\) 7.5\(^{\circ}\) relative to the horizontal image axis. This interval accounted for 20.9\% of the grains in this subset (Figure~\ref{fig16}e).

We express grain elongation as the ratio of the short to the long side of the bounding rectangle, \(B/L\). Circularity is given by \(C=4\pi A/P^2\), where \(A\) is the cross-sectional area of the grain and \(P\) is its perimeter. Values of \(C\) close to 1 indicate a nearly circular outline (Figure~\ref{fig16}f).

Roundness describes the degree to which the corners of a grain have been worn smooth. The rightmost pair in Figure~\ref{fig16}g illustrates the distinction. The two grains have similar \(B/L\) ratios (0.96 and 0.98), yet the first has sharp corners and the second has rounded corners. Together, these measurements help interpret sediment transport and deposition.

\section{Discussion}\label{sec:disc}
Geoscientists have long accumulated large collections of core thin-section images and other geological records, yet their potential value remains largely untapped owing to the lack of systematic organization, annotation, and management. In building Mineral-Inst, we found that for a task as highly diverse as thin-section petrography, continually collecting high-quality, representative training data often carries greater practical significance than increasing model complexity alone. In conventional workflows, however, annotation and training are decoupled, making low-cost, sustained dataset expansion difficult. To address this, our data flywheel tightly couples the two processes so that every iterative improvement of the model directly assists annotators in processing the next batch of images. Because training time, inference speed, and cross-domain adaptability directly govern the rate at which the dataset can grow, we placed particular emphasis on architectural simplicity and computational efficiency when designing MineralPose.

Although geological characteristics often differ markedly across study areas, thin sections from the same study area or well interval typically share strong feature similarity, as do different fields of view within the same thin section. This local consistency inherent to geological data provides a natural foundation for few-shot adaptation: when the model encounters unfamiliar petrofacies, manually correcting predictions on only a small set of representative images can substantially improve segmentation performance in that study area; continually returning these corrected annotations to the training pool broadens the spectrum of geological features represented in the dataset, turning every deployment in a new study area into an opportunity to strengthen the general-purpose model.

At the same time, as model-assisted annotations account for a growing share of the dataset, systematic errors may accumulate if predictions enter subsequent rounds of training without screening. Sustained data curation must therefore be accompanied by rigorous quality control workflows that ensure traceable data provenance and expert review of difficult samples; automatically identifying the samples most likely to improve model performance, so that limited expert annotation time is directed toward the most valuable data, is also a key priority for future work. Furthermore, this study currently focuses on mineral grain instance segmentation, whereas a comprehensive petrographic description also requires mineral identification and the analysis of grain contact relationships, pore structure, and diagenesis.

Collectively, these findings demonstrate that the sustained accumulation and effective utilization of high-quality data are key to advancing intelligent petrographic analysis into practical application. Taking our work on Mineral-Inst and MineralPose and our open-sharing initiative as a starting point, we encourage more research groups, geological surveys, and industry partners to advance the standardized management and open sharing of core thin sections and other geological data, build more diverse, large-scale thin-section datasets akin to Mineral-Inst for broader petrographic analysis tasks, transform scattered traditional thin-section archives into long-term reusable community resources, and jointly drive continued progress in intelligent thin-section analysis and related geoscience fields.

\section{Data and platform availability}\label{sec:avail}
The MineralPose repository is hosted at \url{https://github.com/shipcommander/MineralPose}. The project page (\url{https://shipcommander.github.io/MineralPose/}) provides interactive side-by-side comparisons of original thin-section images and predicted grain masks across diverse fields of view, together with visual summaries of the experimental results. InsightCore supports online grain size analysis at \url{https://www.insightcore.cn/}. We plan to provide an inference API for the pretrained model after publication. Some geological records in Mineral-Inst are confidential. We will release eligible thin-section images and their grain annotations in stages, subject to data security, confidentiality, and licensing requirements.

\section*{Acknowledgments}\label{sec:ack}
We thank the Supercomputing Center of the University of Science and Technology of China for providing access to four NVIDIA A100 GPUs with 40~GB of memory each. These resources were essential to our experiments.

\begingroup
\small
\setlength{\bibsep}{3.0pt plus .5pt}
\renewcommand{\bibnumfmt}[1]{[#1]\hfill}

\endgroup

\begin{thebibliography}{99}
\raggedright

\bibitem{r1} Schäfer, A., Teyssen, T., 1987. Size, shape and orientation of grains in sands and sandstones---image analysis applied to rock thin-sections. Sedimentary Geology 52(3--4), 251--271. \href{https://doi.org/10.1016/0037-0738(87)90064-9}{\nolinkurl{doi:10.1016/0037-0738(87)90064-9}}
\bibitem{r2} Johnson, M. R., 1994. Thin section grain size analysis revisited. Sedimentology 41(5), 985--999. \href{https://doi.org/10.1111/j.1365-3091.1994.tb01436.x}{\nolinkurl{doi:10.1111/j.1365-3091.1994.tb01436.x}}
\bibitem{r3} Tang, D. G., Milliken, K. L., Spikes, K. T., 2020. Machine learning for point counting and segmentation of arenite in thin section. Marine and Petroleum Geology 120, 104518. \href{https://doi.org/10.1016/j.marpetgeo.2020.104518}{\nolinkurl{doi:10.1016/j.marpetgeo.2020.104518}}
\bibitem{r4} Folk, R. L., Ward, W. C., 1957. Brazos River bar: A study in the significance of grain size parameters. Journal of Sedimentary Petrology 27(1), 3--26. \href{https://doi.org/10.1306/74D70646-2B21-11D7-8648000102C1865D}{\nolinkurl{doi:10.1306/74D70646-2B21-11D7-8648000102C1865D}}
\bibitem{r5} McLaren, P., Bowles, D., 1985. The effects of sediment transport on grain-size distributions. Journal of Sedimentary Petrology 55(4), 457--470. \href{https://doi.org/10.1306/212F86FC-2B24-11D7-8648000102C1865D}{\nolinkurl{doi:10.1306/212F86FC-2B24-11D7-8648000102C1865D}}
\bibitem{r6} Spychala, Y. T., Ramaaker, T. A. B., Eggenhuisen, J. T., Grundvåg, S.-A., Pohl, F., Wróblewska, S., 2022. Proximal to distal grain-size distribution of basin-floor lobes: A study from the Battfjellet Formation, Central Tertiary Basin, Svalbard. The Depositional Record 8(2), 436--456. \href{https://doi.org/10.1002/dep2.167}{\nolinkurl{doi:10.1002/dep2.167}}
\bibitem{r7} Beard, D. C., Weyl, P. K., 1973. Influence of texture on porosity and permeability of unconsolidated sand. AAPG Bulletin 57(2), 349--369. \href{https://doi.org/10.1306/819A4272-16C5-11D7-8645000102C1865D}{\nolinkurl{doi:10.1306/819A4272-16C5-11D7-8645000102C1865D}}
\bibitem{r8} Houseknecht, D. W., 1987. Assessing the relative importance of compaction processes and cementation to reduction of porosity in sandstones. AAPG Bulletin 71(6), 633--642. \href{https://doi.org/10.1306/9488787F-1704-11D7-8645000102C1865D}{\nolinkurl{doi:10.1306/9488787F-1704-11D7-8645000102C1865D}}
\bibitem{r9} Lundegard, P. D., 1992. Sandstone porosity loss: A ``big picture'' view of the importance of compaction. Journal of Sedimentary Petrology 62(2), 250--260. \href{https://doi.org/10.1306/D42678D4-2B26-11D7-8648000102C1865D}{\nolinkurl{doi:10.1306/D42678D4-2B26-11D7-8648000102C1865D}}
\bibitem{r10} Liu, H., Ren, Y.-L., Li, X., et al., 2022. Rock thin-section analysis and identification based on artificial intelligent technique. Petroleum Science 19(4), 1605--1621. \href{https://doi.org/10.1016/j.petsci.2022.03.011}{\nolinkurl{doi:10.1016/j.petsci.2022.03.011}}
\bibitem{r11} Sylvester, Z., Stockli, D. F., Howes, N., Roberts, K., Malkowski, M. A., Poros, Z., Martindale, R. C., Bai, W., 2025. Segmenteverygrain: A Python module for segmentation of grains in images. Journal of Open Source Software 10(112), 7953. \href{https://doi.org/10.21105/joss.07953}{\nolinkurl{doi:10.21105/joss.07953}}
\bibitem{r12} Zheng, D., Hou, L., Hu, X., Hou, M., Dong, K., Hu, S., Teng, R., Ma, C., 2024. Sediment grain segmentation in thin-section images using dual-modal Vision Transformer. Computers \& Geosciences 191, 105664. \href{https://doi.org/10.1016/j.cageo.2024.105664}{\nolinkurl{doi:10.1016/j.cageo.2024.105664}}
\bibitem{r13} Asmussen, P., Conrad, O., Günther, A., Kirsch, M., Riller, U., 2015. Semi-automatic segmentation of petrographic thin section images using a ``seeded-region growing algorithm'' with an application to characterize wheathered subarkose sandstone. Computers \& Geosciences 83, 89--99. \href{https://doi.org/10.1016/j.cageo.2015.05.001}{\nolinkurl{doi:10.1016/j.cageo.2015.05.001}}
\bibitem{r14} Jiang, F., Gu, Q., Hao, H., Li, N., Wang, B., Hu, X., 2018. A method for automatic grain segmentation of multi-angle cross-polarized microscopic images of sandstone. Computers \& Geosciences 115, 143--153. \href{https://doi.org/10.1016/j.cageo.2018.03.010}{\nolinkurl{doi:10.1016/j.cageo.2018.03.010}}
\bibitem{r15} Maitre, J., Bouchard, K., Bédard, L. P., 2019. Mineral grains recognition using computer vision and machine learning. Computers \& Geosciences 130, 84--93. \href{https://doi.org/10.1016/j.cageo.2019.05.009}{\nolinkurl{doi:10.1016/j.cageo.2019.05.009}}
\bibitem{r16} Rubo, R. A., de Carvalho Carneiro, C., Michelon, M. F., Gioria, R. S., 2019. Digital petrography: Mineralogy and porosity identification using machine learning algorithms in petrographic thin section images. Journal of Petroleum Science and Engineering 183, 106382. \href{https://doi.org/10.1016/j.petrol.2019.106382}{\nolinkurl{doi:10.1016/j.petrol.2019.106382}}
\bibitem{r17} Saxena, N., Day-Stirrat, R. J., Hows, A., Hofmann, R., 2021. Application of deep learning for semantic segmentation of sandstone thin sections. Computers \& Geosciences 152, 104778. \href{https://doi.org/10.1016/j.cageo.2021.104778}{\nolinkurl{doi:10.1016/j.cageo.2021.104778}}
\bibitem{r18} Bukharev, A., Budennyy, S., Lokhanova, O., Belozerov, B., Zhukovskaya, E., 2018. The task of instance segmentation of mineral grains in digital images of rock samples (thin sections). 2018 International Conference on Artificial Intelligence Applications and Innovations (IC-AIAI), 18--23. \href{https://doi.org/10.1109/IC-AIAI.2018.8674449}{\nolinkurl{doi:10.1109/IC-AIAI.2018.8674449}}
\bibitem{r19} Su, C., Xu, S.-J., Zhu, K.-Y., Zhang, X.-C., 2020. Rock classification in petrographic thin section images based on concatenated convolutional neural networks. Earth Science Informatics 13(4), 1477--1484. \href{https://doi.org/10.1007/s12145-020-00505-1}{\nolinkurl{doi:10.1007/s12145-020-00505-1}}
\bibitem{r20} Kirillov, A., Mintun, E., Ravi, N., et al., 2023. Segment Anything. 2023 IEEE/CVF International Conference on Computer Vision (ICCV), 3992--4003. \href{https://doi.org/10.1109/ICCV51070.2023.00371}{\nolinkurl{doi:10.1109/ICCV51070.2023.00371}}
\bibitem{r21} Zha, D., Bhat, Z. P., Lai, K.-H., Yang, F., Jiang, Z., Zhong, S., Hu, X., 2025. Data-centric artificial intelligence: A survey. ACM Computing Surveys 57(5), 129, 1--42. \href{https://doi.org/10.1145/3711118}{\nolinkurl{doi:10.1145/3711118}}
\bibitem{r22} Koeshidayatullah, A., Morsilli, M., Lehrmann, D. J., Al-Ramadan, K., Payne, J. L., 2020. Fully automated carbonate petrography using deep convolutional neural networks. Marine and Petroleum Geology 122, 104687. \href{https://doi.org/10.1016/j.marpetgeo.2020.104687}{\nolinkurl{doi:10.1016/j.marpetgeo.2020.104687}}
\bibitem{r23} Koh, P. W., Sagawa, S., Marklund, H., et al., 2021. WILDS: A benchmark of in-the-wild distribution shifts. Proceedings of the 38th International Conference on Machine Learning. Proceedings of Machine Learning Research 139, 5637--5664. \href{https://proceedings.mlr.press/v139/koh21a.html}{\nolinkurl{https://proceedings.mlr.press/v139/koh21a.html}}
\bibitem{r24} Archit, A., Freckmann, L., Nair, S., et al., 2025. Segment Anything for Microscopy. Nature Methods 22(3), 579--591. \href{https://doi.org/10.1038/s41592-024-02580-4}{\nolinkurl{doi:10.1038/s41592-024-02580-4}}
\bibitem{r25} Sofiiuk, K., Petrov, I. A., Konushin, A., 2022. Reviving iterative training with mask guidance for interactive segmentation. 2022 IEEE International Conference on Image Processing (ICIP), 3141--3145. \href{https://doi.org/10.1109/ICIP46576.2022.9897365}{\nolinkurl{doi:10.1109/ICIP46576.2022.9897365}}
\bibitem{r26} Jocher, G., Qiu, J., Liu, M., Lyu, S., Akyon, F. C., Kalfaoglu, M. E., 2026. Ultralytics YOLO26: Unified real-time end-to-end vision models. arXiv preprint arXiv:2606.03748. \href{https://arxiv.org/abs/2606.03748}{\nolinkurl{arXiv:2606.03748}}
\bibitem{r27} Flügel, E., 2010. Microfacies of Carbonate Rocks: Analysis, Interpretation and Application, second ed. Springer, Berlin, Heidelberg. \href{https://doi.org/10.1007/978-3-642-03796-2}{\nolinkurl{doi:10.1007/978-3-642-03796-2}}
\bibitem{r28} Hu, E. J., Shen, Y., Wallis, P., Allen-Zhu, Z., Li, Y., Wang, S., Wang, L., Chen, W., 2022. LoRA: Low-rank adaptation of large language models. International Conference on Learning Representations (ICLR). \href{https://arxiv.org/abs/2106.09685}{\nolinkurl{arXiv:2106.09685}}
\bibitem{r29} Ran, W., Zhang, W., Pang, S., et al., 2025. Correlated low-rank adaptation for ConvNets. Advances in Neural Information Processing Systems 38. \href{https://doi.org/10.52202/085713-4254}{\nolinkurl{doi:10.52202/085713-4254}}
\bibitem{r30} Kirillov, A., Wu, Y., He, K., Girshick, R., 2020. PointRend: Image segmentation as rendering. Proceedings of the IEEE/CVF Conference on Computer Vision and Pattern Recognition (CVPR), 9799--9808. \href{https://doi.org/10.1109/CVPR42600.2020.00982}{\nolinkurl{doi:10.1109/CVPR42600.2020.00982}}
\bibitem{r31} Cheng, H. K., Chung, J., Tai, Y. W., Tang, C. K., 2020. CascadePSP: Toward class-agnostic and very high-resolution segmentation via global and local refinement. Proceedings of the IEEE/CVF Conference on Computer Vision and Pattern Recognition (CVPR), 8890--8899. \href{https://arxiv.org/abs/2005.02551}{\nolinkurl{arXiv:2005.02551}}
\bibitem{r32} Wu, X., Xiao, L., Sun, Y., Zhang, J., Ma, T., He, L., 2022. A survey of human-in-the-loop for machine learning. Future Generation Computer Systems, 135, 364--381. \href{https://doi.org/10.1016/j.future.2022.05.014}{\nolinkurl{doi:10.1016/j.future.2022.05.014}}
\bibitem{r33} Bolya, D., Zhou, C., Xiao, F., Lee, Y. J., 2019. YOLACT: Real-time instance segmentation. Proceedings of the IEEE/CVF International Conference on Computer Vision (ICCV), 9157--9166. \href{https://arxiv.org/abs/1904.02689}{\nolinkurl{arXiv:1904.02689}}
\bibitem{r34} Ronneberger, O., Fischer, P., Brox, T., 2015. U-Net: Convolutional networks for biomedical image segmentation. Medical Image Computing and Computer-Assisted Intervention (MICCAI), 234--241. \href{https://doi.org/10.1007/978-3-319-24574-4_28}{\nolinkurl{doi:10.1007/978-3-319-24574-4_28}}
\bibitem{r35} Wu, Y., He, K., 2018. Group normalization. Proceedings of the European Conference on Computer Vision (ECCV), 3--19. \href{https://arxiv.org/abs/1803.08494}{\nolinkurl{arXiv:1803.08494}}
\bibitem{r36} Feng, W., He, F., Zhou, Y., Yang, J., 2020. A micrograph dataset of Permian volcanolithic sandstone-laden fragments from southwest China. China Scientific Data 5(3). \href{https://doi.org/10.11922/csdata.2020.0024.zh}{\nolinkurl{doi:10.11922/csdata.2020.0024.zh}}
\bibitem{r37} Ma, Q., Chai, R., Yang, J., Du, Y., Dai, X., 2020. A microscopic image dataset of Mesozoic metamorphic grains bearing sandstones from mid-Yangtze, China. China Scientific Data 5(3). \href{https://doi.org/10.11922/csdata.2020.0053.zh}{\nolinkurl{doi:10.11922/csdata.2020.0053.zh}}
\bibitem{r38} Ma, R., Liu, C., Yang, J., Wang, Y., Liu, J., 2020. A carbonate microscopic image dataset of the Permo-Carboniferous Taiyuan Formation from the southern margin of North China Block. China Scientific Data 5(3). \href{https://doi.org/10.11922/csdata.2020.0052.zh}{\nolinkurl{doi:10.11922/csdata.2020.0052.zh}}
\bibitem{r39} Xu, Y., Hu, X., Sun, G., 2020. A photomicrograph dataset of mid-Cretaceous rocks from Langshan Formation in northern Lhasa Terrane, Tibet. China Scientific Data 5(3). \href{https://doi.org/10.11922/csdata.2020.0049.zh}{\nolinkurl{doi:10.11922/csdata.2020.0049.zh}}
\bibitem{r40} Qi, Z., Hou, M., Xu, S., He, L., Tang, Z., Zhang, M., 2020. A microscopic image dataset of Sinian carbonate from Dengying Formation on the northwestern margin of Upper Yangtze. China Scientific Data 5(3). \href{https://doi.org/10.11922/csdata.2020.0069.zh}{\nolinkurl{doi:10.11922/csdata.2020.0069.zh}}
\bibitem{r41} Li, K., Song, J., Liu, S., Feng, Y., Li, Z., Jin, X., Fan, J., Chen, W., 2023. A dataset of microscopic images of carbonate rocks of Leikoupo Formation of Middle Triassic in the Central Sichuan. China Scientific Data 8(1). \href{https://doi.org/10.11922/11-6035.csd.2021.0054.zh}{\nolinkurl{doi:10.11922/11-6035.csd.2021.0054.zh}}
\bibitem{r42} Zhou, J., Yang, X., Tang, H., Liao, Z., Xie, G., Xiao, C., Zhang, X., Ge, Y., Huang, Y., 2026. A dataset of microscope images of Middle Devonian rock thin sections from the Guanwushan Formation in the Northwestern Sichuan Basin. China Scientific Data 11(1). \href{https://doi.org/10.11922/11-6035.csd.2025.0013.zh}{\nolinkurl{doi:10.11922/11-6035.csd.2025.0013.zh}}
\bibitem{r43} Chai, H., Xing, F., Gu, Q., Chen, X., Zhou, S., 2020. A carbonate micrograph dataset of Feixianguan Formation in northwestern margin of Upper Yangtze. China Scientific Data 5(3). \href{https://doi.org/10.11922/csdata.2020.0007.zh}{\nolinkurl{doi:10.11922/csdata.2020.0007.zh}}
\bibitem{r44} Chang, X., Hou, M., Liu, X., Fan, T., 2020. A micrograph dataset of Late Ordovician carbonate rocks (including bioclasts) in Northwest Tarim and South China. China Scientific Data 5(3). \href{https://doi.org/10.11922/csdata.2020.0059.zh}{\nolinkurl{doi:10.11922/csdata.2020.0059.zh}}
\bibitem{r45} Lai, W., Zhang, Y., Hu, X., Sun, G., 2020. Photomicrograph dataset of Cretaceous siliciclastic rocks from the central-northern Lhasa Terrane, Tibet. China Scientific Data 5(3). \href{https://doi.org/10.11922/csdata.2020.0009.zh}{\nolinkurl{doi:10.11922/csdata.2020.0009.zh}}
\bibitem{r46} Han, Z., Hu, X., 2020. A photomicrograph dataset of Early-Middle Jurassic rocks in the Tibetan Tethys Himalaya. China Scientific Data 5(3). \href{https://doi.org/10.11922/csdata.2020.0048.zh}{\nolinkurl{doi:10.11922/csdata.2020.0048.zh}}
\bibitem{r47} Dong, X., Hu, X., Lai, W., 2020. A photomicrograph dataset of sand grains from the Yarlung Tsangpo, Tibet. China Scientific Data 5(3). \href{https://doi.org/10.11922/csdata.2020.0051.zh}{\nolinkurl{doi:10.11922/csdata.2020.0051.zh}}
\bibitem{r48} Li, J., Hu, X., 2020. A photomicrograph dataset of Late Cretaceous to Early Paleogene carbonate rocks in Tibetan Himalaya. China Scientific Data 5(3). \href{https://doi.org/10.11922/csdata.2020.0072.zh}{\nolinkurl{doi:10.11922/csdata.2020.0072.zh}}
\bibitem{r49} He, K., Gkioxari, G., Dollár, P., Girshick, R., 2017. Mask R-CNN. Proceedings of the IEEE International Conference on Computer Vision (ICCV), 2961--2969. \href{https://doi.org/10.1109/ICCV.2017.322}{\nolinkurl{doi:10.1109/ICCV.2017.322}}
\bibitem{r50} Cheng, B., Misra, I., Schwing, A. G., Kirillov, A., Girdhar, R., 2022. Masked-attention mask transformer for universal image segmentation. Proceedings of the IEEE/CVF Conference on Computer Vision and Pattern Recognition (CVPR), 1280--1289. \href{https://arxiv.org/abs/2112.01527}{\nolinkurl{arXiv:2112.01527}}
\bibitem{r51} Schmidt, U., Weigert, M., Broaddus, C., Myers, G., 2018. Cell detection with star-convex polygons. Medical Image Computing and Computer Assisted Intervention -- MICCAI 2018, 265--273. \href{https://doi.org/10.1007/978-3-030-00934-2_30}{\nolinkurl{doi:10.1007/978-3-030-00934-2_30}}
\bibitem{r52} Siméoni, O., Vo, H. V., Seitzer, M., et al., 2025. DINOv3. arXiv preprint arXiv:2508.10104. \href{https://arxiv.org/abs/2508.10104}{\nolinkurl{arXiv:2508.10104}}
\bibitem{r53} van der Maaten, L., Hinton, G., 2008. Visualizing data using t-SNE. Journal of Machine Learning Research 9(86), 2579--2605. \href{https://www.jmlr.org/papers/v9/vandermaaten08a.html}{\nolinkurl{https://www.jmlr.org/papers/v9/vandermaaten08a.html}}
\bibitem{r54} Shi, G., Hu, Z., Li, Y., Liu, C., Guan, J., Chen, H., Hou, M., Wang, F., 2020. A photomicrograph dataset of He-8 Member sandstone from the Upper Paleozoic in northeastern Ordos Basin. Science Data Bank. \href{https://doi.org/10.11922/sciencedb.j00001.00060}{\nolinkurl{doi:10.11922/sciencedb.j00001.00060}}
\bibitem{r55} Wentworth, C. K., 1922. A scale of grade and class terms for clastic sediments. The Journal of Geology 30(5), 377--392. \href{https://doi.org/10.1086/622910}{\nolinkurl{doi:10.1086/622910}}
\end{thebibliography}
\end{document}